\documentclass[letterpaper]{article} % DO NOT CHANGE THIS
\usepackage[preprint]{aaai2027}
\usepackage[hyphens]{url}  % DO NOT CHANGE THIS
\usepackage{graphicx} % DO NOT CHANGE THIS
\usepackage{natbib}  % DO NOT CHANGE THIS AND DO NOT ADD ANY OPTIONS TO IT
\usepackage{caption} % DO NOT CHANGE THIS AND DO NOT ADD ANY OPTIONS TO IT
\usepackage{booktabs}
\usepackage{amsmath}
\usepackage{amssymb}

\newcommand{\method}{ObsOcc}
\definecolor{ceilingcolor}{RGB}{214,38,40}
\definecolor{floorcolor}{RGB}{43,160,43}
\definecolor{wallcolor}{RGB}{158,216,229}
\definecolor{windowcolor}{RGB}{114,158,206}
\definecolor{chaircolor}{RGB}{204,204,91}
\definecolor{bedcolor}{RGB}{255,186,119}
\definecolor{sofacolor}{RGB}{147,102,188}
\definecolor{tablecolor}{RGB}{30,119,181}
\definecolor{tvcolor}{RGB}{188,188,33}
\definecolor{furniturecolor}{RGB}{255,127,12}
\definecolor{objectscolor}{RGB}{196,175,214}
\newcommand{\classheader}[2]{%
  \rotatebox{90}{\textcolor{#1}{\rule{1.6ex}{1.6ex}}\hspace{2pt}#2}%
}
\newcommand{\monoqualimage}[1]{%
  \includegraphics[width=0.15\textwidth]{#1}%
}
\newcommand{\monoqualinput}[2]{%
  \begingroup
  \includegraphics[width=0.15\textwidth]{#1}%
  \llap{\raisebox{3pt}[0pt][0pt]{%
    \textcolor{white}{\scriptsize\bfseries #2}\hspace{3pt}}}%
  \endgroup
}
\newcommand{\streamqualimage}[1]{%
  \ensuremath{\vcenter{\hbox{%
    \includegraphics[width=0.15\textwidth,height=0.82in,keepaspectratio]{#1}}}}%
}
\newcommand{\streamquallabel}[1]{%
  \ensuremath{\vcenter{\hbox{%
    \makebox[0.02\textwidth][c]{\rotatebox[origin=c]{90}{\small #1}}}}}%
}

\title{ObsOcc: Observation-Structured Gaussian Occupancy for Embodied Scenes}
\author{Yanheng Wen\textsuperscript{\rm 1}, Jing Yang\corresponding\textsuperscript{\rm 1,3}, Yuehai Chen\corresponding\textsuperscript{\rm 1}, Yuewen Liu\textsuperscript{\rm 2}, Badong Chen\textsuperscript{\rm 3}, Shaoyi Du\textsuperscript{\rm 3}}
\affiliations{
\textsuperscript{\rm 1}School of Automation Science and Engineering, Xi'an Jiaotong University\\
\textsuperscript{\rm 2}School of Management, Xi'an Jiaotong University\\
\textsuperscript{\rm 3}State Key Laboratory of Human-Machine Hybrid Augmented Intelligence, Xi'an Jiaotong University\\
wenyanheng@stu.xjtu.edu.cn, jasmine1976@xjtu.edu.cn, cyh0518@stu.xjtu.edu.cn}

\begin{document}
\maketitle

\begin{abstract}
Semantic occupancy prediction enables embodied agents to build 3D scene representations by integrating single-frame predictions into a streaming map. Existing ray-based Gaussian methods use rays for candidate sampling before independent regression, overlooking the relationships among candidates originating from the same pixel. For streaming mapping, dense Gaussian memory represents unknown space at high cost, while sparse variants leave primitive-free regions ambiguous between empty and unknown. We present ObsOcc, which preserves the projective structure of observations from decoding to mapping. Its Ray Decoder treats geometry-anchored ray candidates as structured Gaussian queries, allowing ray-wise interaction and query-specific multi-scale feature retrieval through self-attention and deformable cross-attention. For streaming mapping, ObsOcc voxelizes and discards frame Gaussians, then accumulates categorical predictions within an endpoint-and-path update range using a training-free Dirichlet update. A fixed voxel grid provides exact cross-frame correspondence without learned temporal refinement, and the update range separates supported empty voxels from unknown regions. ObsOcc achieves state-of-the-art performance, reaching 66.96 IoU and 61.74 mIoU on Occ-ScanNet, and 63.31 IoU and 57.12 mIoU on EmbodiedOcc-ScanNet.
\end{abstract}

\begin{links}
  \link{Code}{https://github.com/lurrrt/ObsOcc}
\end{links}

\section{Introduction}
Embodied agents require a persistent 3D representation that supports reasoning about visible objects as well as occupied, free, and unknown space for navigation and interaction~\citep{hornung2013octomap}. Semantic occupancy provides such a unified volumetric description of scene geometry and semantics. Using RGB cameras, monocular occupancy converts each image into a complete local 3D prediction, while embodied occupancy accumulates posed frame predictions into a persistent global scene~\citep{cao2022monoscene,yu2024iso,wu2025embodiedocc}. They therefore form consecutive stages of an observation-to-map perception pipeline. Semantic Gaussians offer a flexible shared representation for both stages~\citep{huang2024gaussianformer,wu2025embodiedocc}.

\begin{figure}[t]
  \centering
  \includegraphics[width=0.89\columnwidth]{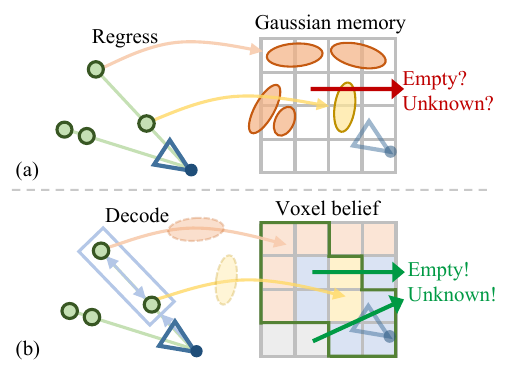}
  \caption{Motivation. (a) GPOcc~\citep{zhou2026gpocc} independently regresses ray candidates and retains sparse Gaussian memory. These separate choices overlook ray organization and conflate supported empty with unknown, respectively. (b) ObsOcc addresses them with query decoding and a sparse voxel belief.}
  \label{fig:motivation}
\end{figure}

Existing Gaussian pipelines, however, exhibit limitations at both stages. For monocular prediction, GPOcc~\citep{zhou2026gpocc} expands surface priors into candidates along camera rays, but uses the ray mainly to determine their placement. These candidates then inherit the pixel feature and regress their Gaussian attributes independently, so their common origin no longer organizes feature decoding. Streaming methods face a separate representation trade-off. EmbodiedOcc~\citep{wu2025embodiedocc} initializes the global scene with Gaussians and refines observed regions, and its initially uniform state represents unknown space but requires scene-wide allocation. TGSFormer~\citep{qian2026tgsformer} instead maintains and refines sparse Gaussian memory, while GPOcc~\citep{zhou2026gpocc} merges geometry-guided frame Gaussians without temporal training. Both reduce allocation, but missing primitives do not indicate whether a region is supported as empty or remains unknown, as illustrated in Figure~\ref{fig:motivation}(a).

These limitations concern two complementary structures of a camera observation. Before decoding, depth candidates lifted from one pixel remain related through their shared ray. After decoding, the frame prediction comprises categorical voxel values and the spatial range over which they update the map. Independent regression does not explicitly model the former, while sparse Gaussian memory does not retain the latter. We therefore preserve observation structure from ray-query decoding to voxel mapping.

We present ObsOcc, which preserves this structure at both stages, as shown in Figure~\ref{fig:motivation}(b). A Ray Lifter forms geometry-anchored depth queries, and a Ray Decoder organizes them through ray-wise interaction and query-specific multi-scale feature retrieval. The decoded semantic Gaussians support single-frame inference but remain transient during streaming: they are transformed, voxelized on a fixed world grid, and discarded. Their categorical prediction and endpoint-and-path range form a voxel observation that updates a sparse persistent belief through a training-free Dirichlet rule. Fixed voxel indices provide exact cross-frame correspondence. This design brings two benefits. The persistent belief retains and accumulates empty predictions from past observations without treating unobserved space as empty. Only voxels that enter an update range are allocated, avoiding scene-wide state initialization.

ObsOcc achieves 66.96 IoU and 61.74 mIoU on Occ-ScanNet, and 63.31 IoU and 57.12 mIoU on EmbodiedOcc-ScanNet, establishing new state of the art on both benchmarks. Matched-schedule ablations isolate ray-wise query decoding, and fixed-predictor streaming ablations isolate the persistent representation and update rule. Across all test scenes, ObsOcc averages 2.70 MiB of per-scene peak persistent state, 14.4$\times$ and 8.6$\times$ less than Gaussian merge and refine baselines, respectively.

Our contributions are as follows:
\begin{itemize}
  \item We introduce an observation-structured formulation of Gaussian occupancy and a Ray Decoder that jointly decodes geometry-anchored Gaussian queries from the same pixel while retrieving query-specific multi-scale features.
  \item We carry the same observation-centered formulation into streaming with a training-free Dirichlet update over occupied endpoints and ray-traversed voxels. The persistent state contains only sparse voxel beliefs, without Gaussian memory.
  \item We establish state-of-the-art performance on Occ-ScanNet and EmbodiedOcc-ScanNet.
\end{itemize}

\section{Related Work}

\subsection{Monocular Occupancy Prediction}
Semantic scene completion jointly infers voxel occupancy and semantics from a single depth observation~\citep{song2017sscnet}. MonoScene~\citep{cao2022monoscene} extended it to monocular RGB input, while ISO~\citep{yu2024iso} targeted scalable indoor scenes. For autonomous driving, TPVFormer~\citep{huang2023tpvformer} uses tri-perspective views, SurroundOcc~\citep{wei2023surroundocc} lifts multi-camera features into a dense 3D volume, OccFormer~\citep{zhang2023occformer} processes voxel features with dual-path attention, and COTR~\citep{ma2024cotr} learns a compact occupancy representation. Query-based occupancy methods employ structured queries: VoxFormer~\citep{li2023voxformer} expands depth-derived sparse voxel queries, DepthSSC~\citep{yao2025depthssc} selects voxel queries using depth cues, Symphonies~\citep{jiang2024symphonies} introduces contextual instance queries, and QueryOcc~\citep{lilja2026queryocc} learns continuous occupancy from independent spatio-temporal queries. Their queries target voxel, instance, or continuous occupancy representations.

Gaussian methods represent occupancy with semantic primitives. GaussianFormer~\citep{huang2024gaussianformer} refines initialized 3D Gaussians, GaussianFormer-2~\citep{huang2025gaussianformer2} uses probabilistic Gaussian superposition, and GaussTR~\citep{jiang2025gausstr} aligns feed-forward Gaussians with foundation-model features. Geometry-guided methods reduce redundancy: SplatSSC~\citep{qian2026splatssc} concentrates Gaussians around a depth prior, while GPOcc~\citep{zhou2026gpocc} expands surface predictions into volumetric candidates along rays. RayFormer~\citep{chu2024rayformer} aligns object-query placement and feature sampling with rays for multi-camera 3D detection. Inspired by query-based decoding~\citep{zhang2026d4rt}, ObsOcc organizes same-pixel candidates as a geometry-anchored Gaussian query group for interaction and query-specific retrieval.

\subsection{Embodied Occupancy Mapping}
OctoMap~\citep{hornung2013octomap} stores occupancy beliefs in indexed cells and distinguishes occupied, free, and unknown space. SemanticFusion~\citep{mccormac2017semanticfusion} probabilistically fuses frame-wise semantic predictions into a dense map, while Bayesian spatial kernel inference~\citep{gan2020bayesianspatial} extends occupancy mapping to multi-class semantic probabilities. Closed-form Bayesian updates have also been extended to dynamic semantic occupancy~\citep{unnikrishnan2022dynamicsemantic}, and SCFusion~\citep{wu2020scfusion} incrementally integrates depth-based semantic completion into a global voxel model. Their measured depth or points define update support, which remains unspecified for a local volume completed from a monocular image.

Embodied occupancy extends learned frame-level prediction to online RGB scene understanding. EmbodiedOcc~\citep{wu2025embodiedocc} initializes an unknown scene with a global Gaussian memory and refines locally observed regions, and EmbodiedOcc++~\citep{wang2025embodiedoccplus} further regularizes and selects these updates. EmbodiedOcc's scene-wide initialization retains an unknown prior but allocates Gaussian state before observation. TGSFormer~\citep{qian2026tgsformer} instead maintains sparse Gaussian memory and improves it through learned temporal refinement and confidence-aware fusion. GPOcc~\citep{zhou2026gpocc} also uses sparse Gaussian memory, but directly merges geometry-guided frame primitives without temporal training. In both sparse variants, the primitive set does not explicitly retain where empty space has been supported. ObsOcc decouples the frame representation from persistent state: occupied endpoints and camera-to-endpoint paths define an update range, after which the frame Gaussians are discarded. Its sparse fixed-grid belief provides exact correspondence, separates supported empty from unknown space, and requires neither Gaussian memory nor learned temporal refinement.

\begin{figure*}[t]
  \centering
  \includegraphics[width=\textwidth]{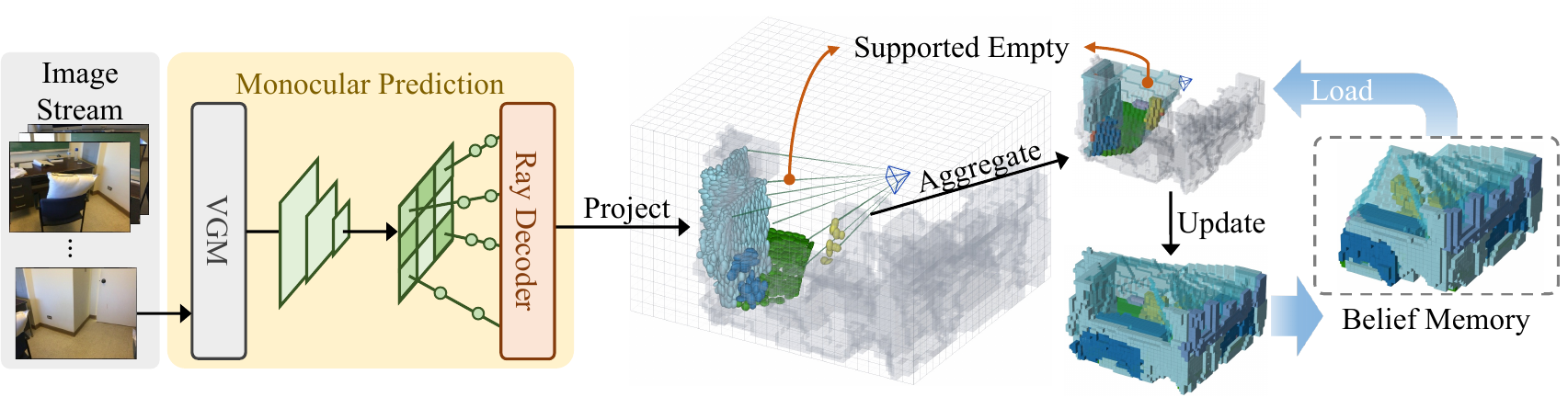}
  \caption{Overview of ObsOcc. The Ray Lifter constructs geometry-anchored depth candidates and represents them as Gaussian queries for the Ray Decoder. The transient semantic Gaussians are voxelized and discarded. Their categorical predictions and endpoint-and-path update range $\mathcal{S}_t$ form a voxel observation for a training-free Dirichlet update.}
  \label{fig:overview}
\end{figure*}

\section{Method}

\subsection{Problem Formulation and Overview}
Given a monocular RGB image $I$ and its camera intrinsics $\mathbf{K}_{\mathrm{cam}}$, our goal is to predict a semantic occupancy grid over a set of voxel centers $\mathcal{V}$. Each voxel is assigned one of $C$ occupied semantic classes or the empty class. For streaming frame $t$, the image and camera parameters form a camera observation $O_t=(I_t,\mathbf{K}_t,\mathbf{T}_t)$, where $\mathbf{T}_t$ is the camera-to-world pose. Following the EmbodiedOcc-ScanNet protocol, $\mathbf{K}_t$ and $\mathbf{T}_t$ are provided for every frame. Its predicted voxel observation is simply
$ \mathcal{Z}_t=(\mathbf{p}_t,\mathcal{S}_t) $,
where $\mathbf{p}_t$ is the categorical voxel prediction and $\mathcal{S}_t$ is its update range. This structure appears at two stages. Each pixel first defines a ray group of related depth candidates. The decoded occupied endpoints and their camera-to-endpoint paths then determine the range over which the frame prediction can update the persistent map. We preserve the former structure in monocular decoding and the latter in streaming mapping.

Figure~\ref{fig:overview} shows the complete framework. A visual geometry backbone extracts a feature pyramid and a surface-centric geometry prior. A Ray Lifter expands each surface point into multiple depth candidates and represents them as Gaussian queries. The Ray Decoder jointly models queries originating from the same pixel and lets each query retrieve its own multi-scale image features. The decoded semantic Gaussians are splatted for single-frame occupancy. For streaming mapping, they are transformed and voxelized on the fixed world grid, then discarded. The voxel observation updates persistent beliefs without additional training. We first detail the learnable single-frame predictor and then describe its training-free streaming extension.

\subsection{Geometry-Anchored Gaussian Queries}
We build on the surface-to-volume sampling of GPOcc~\citep{zhou2026gpocc} and use VGGT~\citep{wang2025vggt} as the visual geometry backbone. Its geometry-aware features are decoded into a multi-scale pyramid $\{\mathbf{F}^{\ell}\}_{\ell=1}^{L}$ and a dense feature map $\mathbf{F}^{a}$. A lightweight convolutional head predicts a surface depth $d_u$ and a positive expansion scale $s_u$ for each feature-map location $u$. Let $(u_x,u_y)$ denote its corresponding image-space coordinate. Following GPOcc, the normalized camera ray is
\begin{equation}
  \begin{aligned}
    x_u&=\frac{u_x-c_x}{f_x},\qquad
    y_u=\frac{u_y-c_y}{f_y},\\
    \mathbf{r}_{u}&=\frac{[x_u,y_u,1]^{\mathsf T}}
    {\sqrt{x_u^2+y_u^2+1}}.
  \end{aligned}
\end{equation}
where $(f_x,f_y)$ and $(c_x,c_y)$ are the focal lengths and principal point. We extend the predicted surface point along this ray as
\begin{equation}
  \begin{aligned}
    \boldsymbol{\mu}_{u,k}
      &=\mathbf{o}+(d_u+\delta_{u,k})\mathbf{r}_u,\\
    \{\delta_{u,k}\}_{k=1}^{K}
      &=\operatorname{linspace}(0,1,K)\,s_u.
  \end{aligned}
  \label{eq:ray-lifting}
\end{equation}
where $\mathbf{o}$ is the camera center and $s_u$ dynamically controls the maximum expansion distance.

After ray lifting, we retain candidates induced by the same pixel as an observation-structured query group. Specifically, the initial query for depth bin $k$ is
\begin{equation}
  \begin{aligned}
    \mathbf{q}^{0}_{u,k}&=W_a\mathbf{f}^{a}_{u}+\mathbf{e}_{k},\\
    \mathbf{Q}^{0}_{u}&=[\mathbf{q}^{0}_{u,1},\ldots,\mathbf{q}^{0}_{u,K}],\\
    \mathbf{p}_{u,k}&=\Pi(\boldsymbol{\mu}_{u,k};\mathbf{K}_{\mathrm{cam}}).
  \end{aligned}
  \label{eq:query-init}
\end{equation}
where $W_a$ projects the pixel feature, $\mathbf{e}_k$ identifies the depth bin, and $\Pi$ projects each center to a normalized image reference point for subsequent feature sampling. We keep the lifted centers fixed during decoding. The decoder predicts Gaussian attributes only.

\subsection{Ray Decoder}
Ray sampling specifies where candidates are placed, while our Ray Decoder additionally preserves how candidates are related by the originating observation. Each decoder layer first applies multi-head self-attention independently within every ray group:
\begin{equation}
  \widetilde{\mathbf{Q}}_{u}=\operatorname{LN}\!\left(
  \mathbf{Q}_{u}+\operatorname{MHSA}(\mathbf{Q}_{u})\right).
  \label{eq:ray-sa}
\end{equation}
The $K$ depth queries can therefore exchange context without mixing unrelated pixels. We use non-causal attention because an occupancy ray may contain multiple occupied intervals, so every query may interact with queries both before and behind it. Grouping attention by ray also avoids global quadratic attention over all $HWK$ candidates: its cost is $\mathcal{O}(HWK^2)$.

Self-attention coordinates the ray queries, after which each query retrieves multi-scale image context through deformable cross-attention~\citep{zhu2021deformabledetr}, using its projected center as the reference point. Although same-ray candidates share the same reference point, their depth embeddings and ray interactions produce distinct query states and therefore different sampling offsets and weights, enabling query-specific feature retrieval.

The cross-attention output is added to the query, normalized, and passed through a residual feed-forward network. We stack two such layers. An attribute MLP then maps every decoded query to Gaussian scale $\mathbf{s}_{u,k}$, rotation $R_{u,k}$, opacity $a_{u,k}$, and semantic logits $\mathbf{c}_{u,k}$. Together with the fixed center from Eq.~\eqref{eq:ray-lifting}, these parameters define a semantic Gaussian
\begin{equation}
  \begin{aligned}
    \mathcal{G}_{u,k}
      &= (\boldsymbol{\mu}_{u,k},\boldsymbol{\Sigma}_{u,k},
          a_{u,k},\mathbf{c}_{u,k}), \\
    \boldsymbol{\Sigma}_{u,k}
      &= R_{u,k}\operatorname{diag}(\mathbf{s}_{u,k}^{2})R_{u,k}^{\mathsf T}.
  \end{aligned}
\end{equation}

\begin{figure}[t]
  \centering
  \includegraphics[width=\columnwidth]{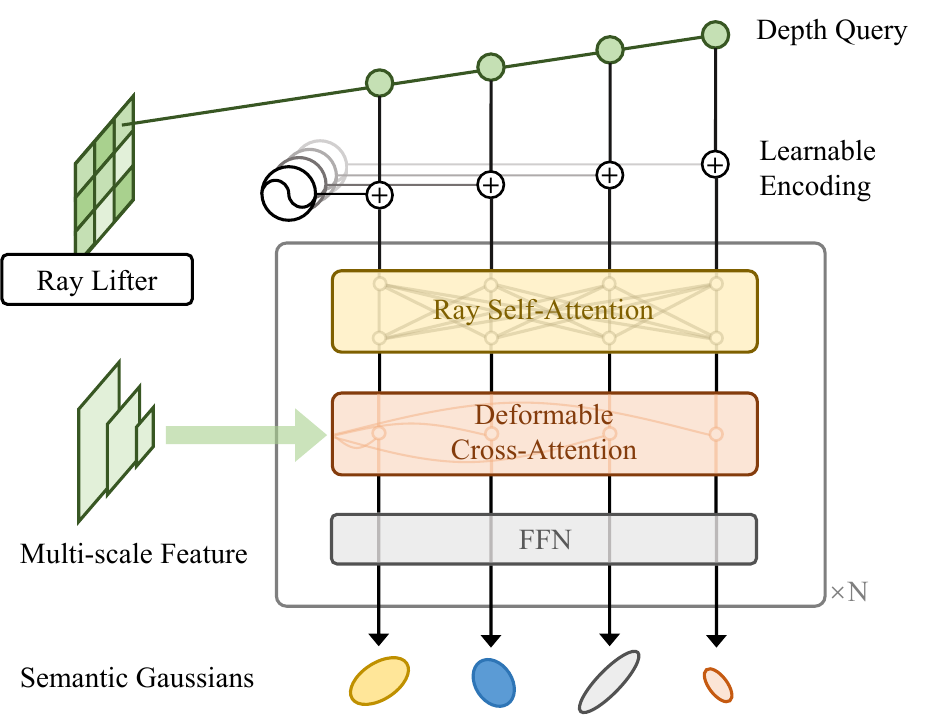}
  \caption{Ray Decoder. A single ray group is shown. Queries interact only within each ray and retrieve query-specific multi-scale image features through deformable cross-attention.}
  \label{fig:ray-decoder}
\end{figure}

\subsection{From Gaussian Queries to Voxel Predictions}
The decoded Gaussians provide a sparse continuous representation, but occupancy is evaluated on a dense voxel grid. Following probabilistic Gaussian superposition~\citep{huang2025gaussianformer2}, we aggregate only Gaussians whose finite rasterization support contains a voxel center $\mathbf{x}$. Let $\mathcal{N}(\mathbf{x})$ denote the indices of these local Gaussians. The occupancy contribution of Gaussian $\mathcal{G}_i$ is
\begin{equation}
  \alpha(\mathbf{x};\mathcal{G}_i)
  =\exp\!\left[-\frac{1}{2}
    (\mathbf{x}-\boldsymbol{\mu}_i)^{\mathsf T}
    \boldsymbol{\Sigma}_i^{-1}(\mathbf{x}-\boldsymbol{\mu}_i)\right].
\end{equation}
Following GaussianFormer-2, $\alpha(\mathbf{x};\mathcal{G}_i)$ models geometry, while the predicted opacity $a_i$ serves as the Gaussian-mixture prior for semantics. Let $p(\mathbf{x}\mid\mathcal{G}_i)$ denote the standard Gaussian density. The occupancy score, semantic score, and categorical voxel distribution are
\begin{equation}
  \begin{aligned}
    \alpha(\mathbf{x})
    &=1-\prod_{i\in\mathcal{N}(\mathbf{x})}
      \left(1-\alpha(\mathbf{x};\mathcal{G}_i)\right),\\
    \mathbf{e}(\mathbf{x})
    &=\frac{\sum_{i\in\mathcal{N}(\mathbf{x})}
      p(\mathbf{x}\mid\mathcal{G}_i)a_i\mathbf{c}_i}
      {\sum_{i\in\mathcal{N}(\mathbf{x})}
      p(\mathbf{x}\mid\mathcal{G}_i)a_i},\\
    \mathbf{p}(\mathbf{x})
    &=\operatorname{softmax}\!\left(
      [\alpha(\mathbf{x})\mathbf{e}(\mathbf{x}),\,1-\alpha(\mathbf{x})]
      \right).
  \end{aligned}
  \label{eq:voxel-pred}
\end{equation}
Here, $\mathbf{c}_i$ and $\mathbf{e}(\mathbf{x})$ are semantic logits, while $\mathbf{p}(\mathbf{x})$ is the normalized categorical prediction used for monocular inference and streaming mapping.

\begin{figure}[t]
  \centering
  \includegraphics[width=\columnwidth]{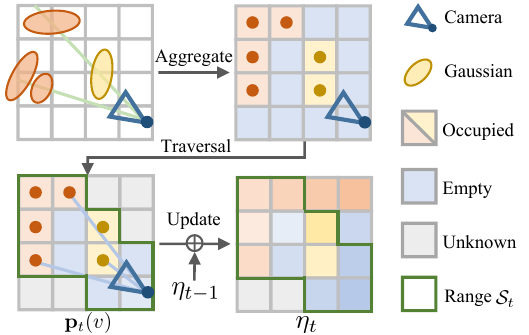}
  \caption{Streaming voxel observation and belief update. Frame Gaussians yield categorical predictions $\mathbf{p}_t(v)$, while camera-to-endpoint traversal defines the update range $\mathcal{S}_t$. Within this range, $\mathbf{p}_t(v)$ updates the previous Dirichlet belief, while unallocated voxels remain unknown. In $\mathbf{P}_t(v)$, color indicates the predicted class and stronger color indicates higher confidence.}
  \label{fig:streaming-method}
\end{figure}

\begin{figure*}[t]
  \centering
  \begin{tabular}{@{}ccccc@{}}
    \small Input & \small Ground Truth & \small EmbodiedOcc & \small GPOcc & \small ObsOcc (Ours) \\
    \monoqualinput{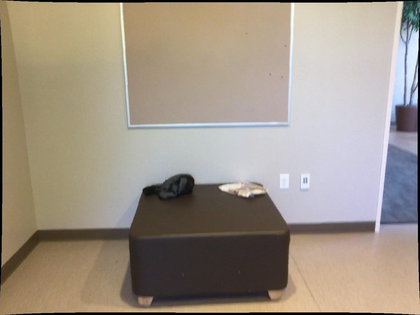}{scene0596\_02/00056} &
    \monoqualimage{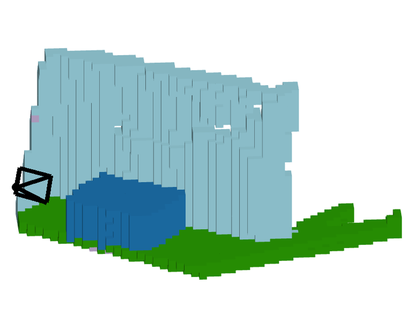} &
    \monoqualimage{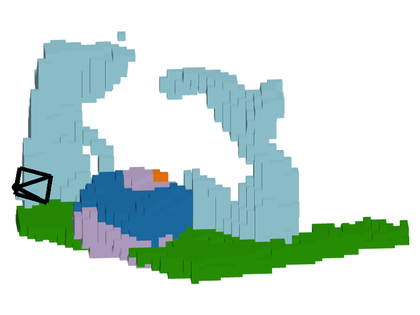} &
    \monoqualimage{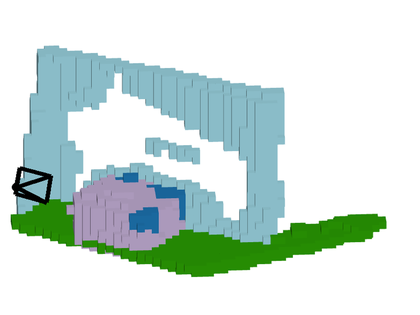} &
    \monoqualimage{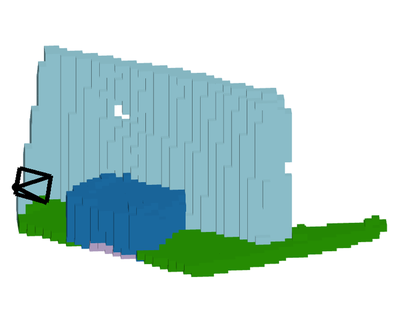} \\[-3pt]
    \monoqualinput{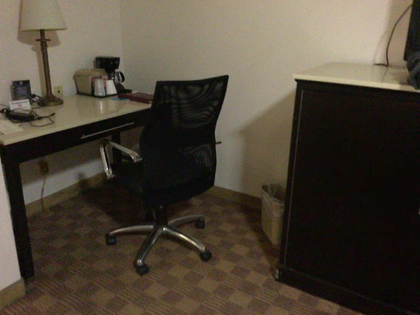}{scene0362\_01/00063} &
    \monoqualimage{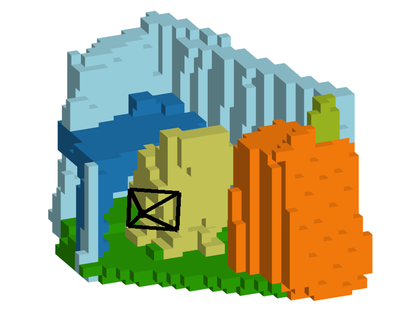} &
    \monoqualimage{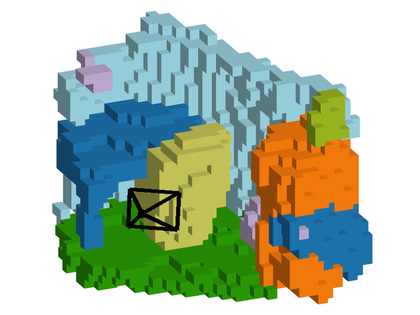} &
    \monoqualimage{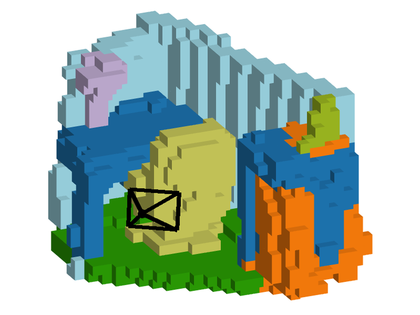} &
    \monoqualimage{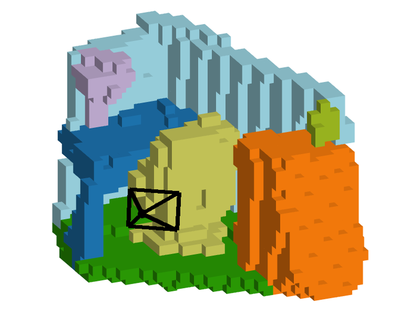} \\[-3pt]
%    \monoqualinput{Figures/mono/05_scene0704_00_00012_rgb.png}{scene0704\_00/00012} &
%    \monoqualimage{Figures/mono/05_scene0704_00_00012_gt.png} &
%    \monoqualimage{Figures/mono/05_scene0704_00_00012_embodiedocc.png} &
%    \monoqualimage{Figures/mono/05_scene0704_00_00012_baseline.png} &
%    \monoqualimage{Figures/mono/05_scene0704_00_00012_obsocc.png} \\[-3pt]
    \monoqualinput{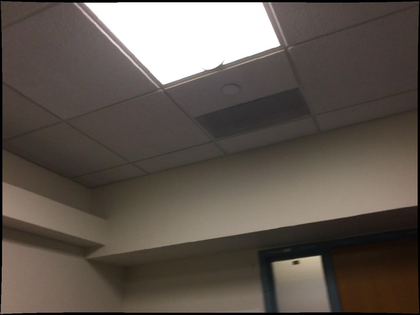}{scene0474\_02/00095} &
    \monoqualimage{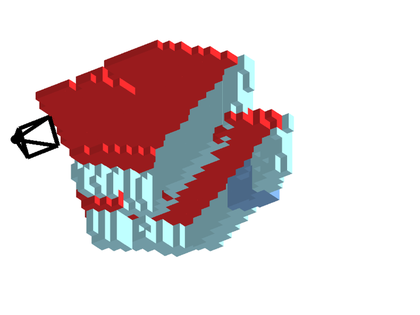} &
    \monoqualimage{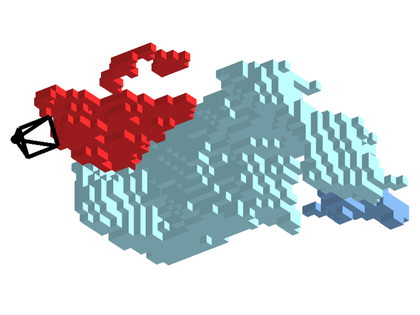} &
    \monoqualimage{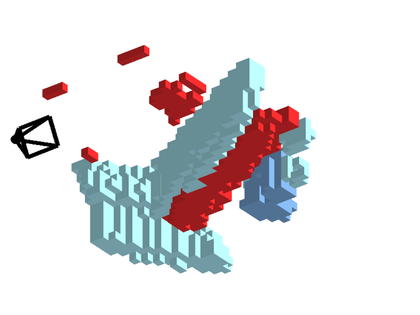} &
    \monoqualimage{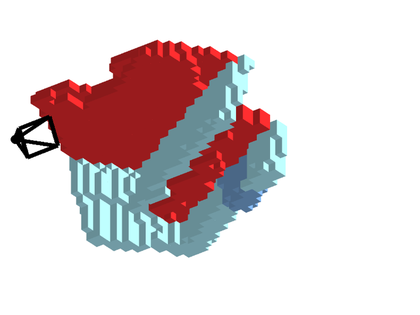}
  \end{tabular}
  \caption{Qualitative comparison on Occ-ScanNet. ObsOcc recovers more complete structural surfaces with fewer holes while preserving object-level semantics.}
  \label{fig:qualitative-mono}
\end{figure*}

\begin{figure*}[t]
  \centering
  \setlength{\tabcolsep}{0pt}
  \begin{tabular*}{\textwidth}{@{\extracolsep{\fill}}ccccccc@{}}
    & \small $t=1$ & \small $t=5$ & \small $t=10$ & \small $t=20$ & \small $t=30$ & \small Final \\
    \streamquallabel{Gaussian Memory} &
    \streamqualimage{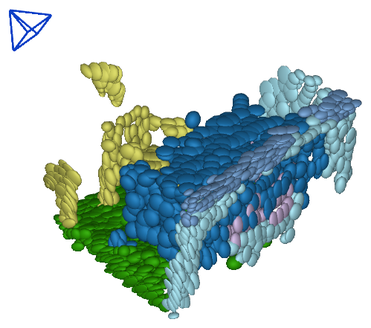} &
    \streamqualimage{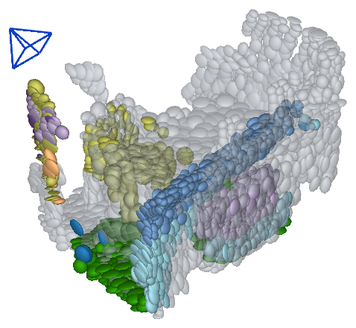} &
    \streamqualimage{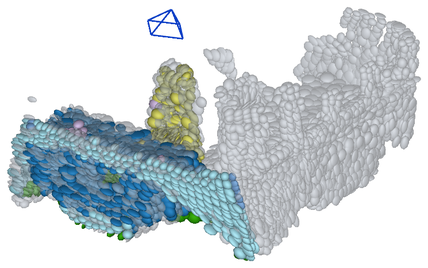} &
    \streamqualimage{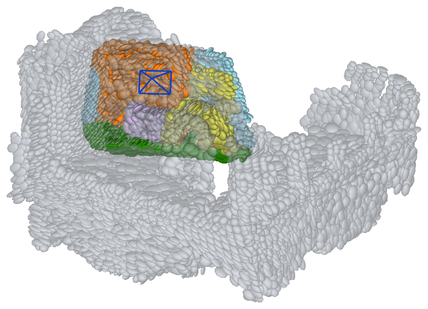} &
    \streamqualimage{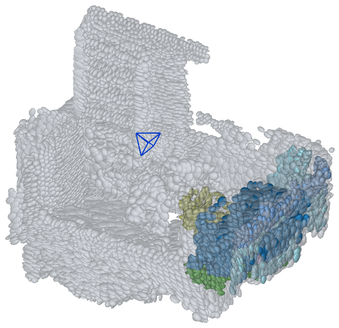} & \streamqualimage{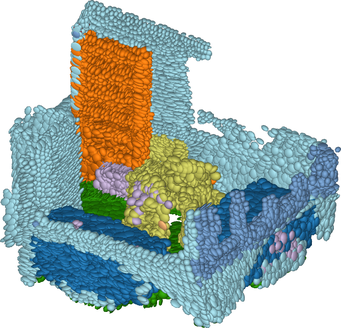} \\
    \noalign{\vskip 4pt}
    \streamquallabel{Voxel Belief} &
    \streamqualimage{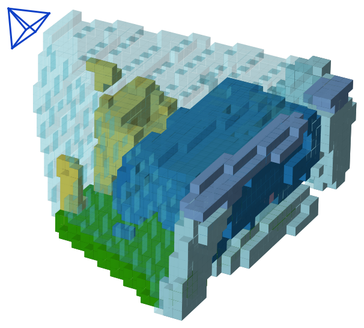} &
    \streamqualimage{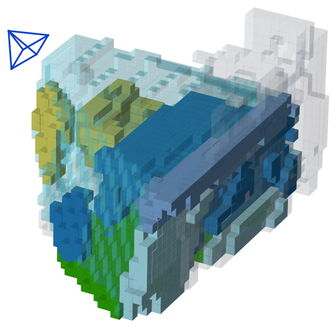} &
    \streamqualimage{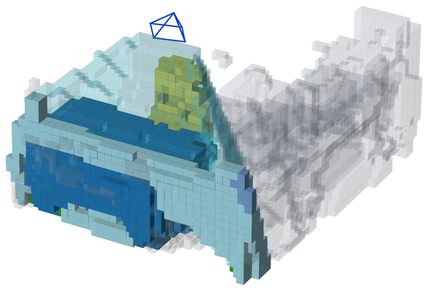} &
    \streamqualimage{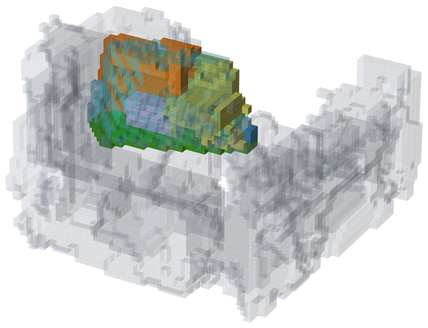} &
    \streamqualimage{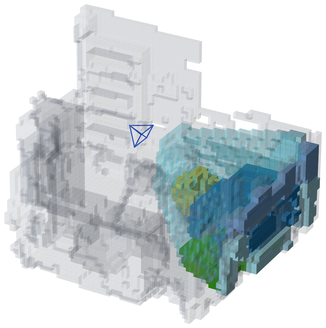} & \streamqualimage{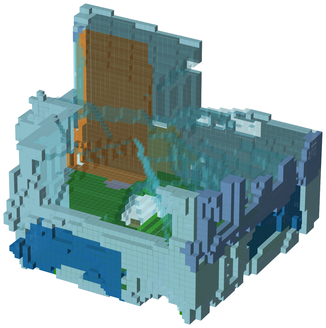}
  \end{tabular*}
  \caption{Streaming scene representations on EmbodiedOcc-ScanNet. Transparent amber voxels denote accumulated supported empty space. Blue frustums indicate the current camera pose, and the two final panels show the complete Gaussian memory and voxel belief without cameras.}
  \label{fig:qualitative-stream}
\end{figure*}

\subsection{Observation-Structured Streaming Mapping}
As shown in Figure~\ref{fig:streaming-method}, we extend the frame predictor to streaming without additional training. Frame Gaussians are transformed to world coordinates, aggregated on a fixed voxel grid $\mathcal{V}^{g}$ to obtain categorical predictions $\mathbf{p}_{t}(v)$, and then discarded. The persistent map is a sparse table of $(C+1)$-dimensional Dirichlet concentration vectors. Fixed voxel indices give exact correspondence between current predictions and historical beliefs without Gaussian matching or learned temporal refinement. A voxel is allocated when it first enters an update range. Unallocated voxels store no state and remain unknown, explicitly distinguishing them from allocated empty predictions. The design bridges the representation gap between Gaussian prediction and voxel memory. This separation may also allow training-free extension of our streaming method to many other Gaussian-based monocular occupancy methods.

To construct the current range $\mathcal{S}_{t}$, we select every voxel covered by frame $t$ whose most probable class is occupied as an endpoint. Digital differential analysis then traverses from the camera center to each endpoint, and the union of endpoints and traversed voxels defines $\mathcal{S}_{t}$. Every endpoint is traced even if its path crosses another predicted occupied voxel, preserving multiple occupied predictions along a ray and the intervals between them. Traversal selects only the update range. Each voxel in $\mathcal{S}_{t}$ contributes its original distribution $\mathbf{p}_{t}(v)$, allowing predicted empty voxels in occluded intervals between occupied regions to be accumulated. Voxels outside $\mathcal{S}_{t}$ receive no current update.

Each frame distribution within this range contributes one unit of soft categorical count:
\begin{equation}
  \begin{aligned}
    \boldsymbol{\eta}_{t}(v)
    &=\begin{cases}
      \boldsymbol{\eta}_{t-1}(v)+\mathbf{p}_{t}(v),
        & v\in\mathcal{S}_{t},\\
      \boldsymbol{\eta}_{t-1}(v), & v\notin\mathcal{S}_{t},
    \end{cases}\\
    \mathbf{P}_{t}(v)
    &=\frac{\boldsymbol{\eta}_{t}(v)}
    {\sum_c \eta_{t,c}(v)},\\
    \widehat{y}_{t}(v)
    &=\arg\max_c P_{t,c}(v).
  \end{aligned}
  \label{eq:dirichlet}
\end{equation}
Here, $\mathbf{P}_{t}(v)$ is the normalized voxel belief and $\widehat{y}_{t}(v)$ its predicted class. A newly allocated concentration is initialized with $\mathbf{p}_{t}(v)$. Since $\sum_c p_t(c\mid v)=1$, its concentration sum counts updates and $\mathbf{P}_{t}(v)$ is their cumulative mean. An isolated erroneous frame therefore contributes only one soft count, allowing consistent history to suppress its effect. Accumulating the full distribution retains each frame's soft categorical prediction and enables consensus across observations.

\begin{table*}[t]
\centering
\small
\begin{tabular}{@{}l@{\hspace{6pt}}|@{\hspace{6pt}}c@{\hspace{6pt}}|@{\hspace{6pt}}*{10}{c@{\hspace{6pt}}}c@{\hspace{6pt}}|@{\hspace{6pt}}c@{}}
\toprule
Method & IoU & \classheader{ceilingcolor}{Ceiling} & \classheader{floorcolor}{Floor} & \classheader{wallcolor}{Wall} & \classheader{windowcolor}{Window} & \classheader{chaircolor}{Chair} & \classheader{bedcolor}{Bed} & \classheader{sofacolor}{Sofa} & \classheader{tablecolor}{Table} & \classheader{tvcolor}{TV} & \classheader{furniturecolor}{Furniture} & \classheader{objectscolor}{Objects} & mIoU \\
\midrule
TPVFormer~\citep{huang2023tpvformer} & 33.39 & 6.96 & 32.97 & 14.41 & 9.10 & 24.01 & 41.49 & 45.44 & 28.61 & 10.66 & 35.37 & 25.31 & 24.94 \\
GaussianFormer~\citep{huang2024gaussianformer} & 40.91 & 20.70 & 42.00 & 23.40 & 17.40 & 27.00 & 44.30 & 44.80 & 32.70 & 15.30 & 36.70 & 25.00 & 29.93 \\
MonoScene~\citep{cao2022monoscene} & 41.60 & 15.17 & 44.71 & 22.41 & 12.55 & 26.11 & 27.03 & 35.91 & 28.32 & 6.57 & 32.16 & 19.84 & 24.62 \\
ISO~\citep{yu2024iso} & 42.16 & 19.88 & 41.88 & 22.37 & 16.98 & 29.09 & 42.43 & 42.00 & 29.60 & 10.62 & 36.36 & 24.61 & 28.71 \\
SurroundOcc~\citep{wei2023surroundocc} & 42.52 & 18.90 & 49.30 & 24.80 & 18.00 & 26.80 & 42.00 & 44.10 & 32.90 & 18.60 & 36.80 & 26.90 & 30.83 \\
EmbodiedOcc~\citep{wu2025embodiedocc} & 53.55 & 39.60 & 50.40 & 41.40 & 31.70 & 40.90 & 55.00 & 61.40 & 44.00 & 36.10 & 53.90 & 42.20 & 45.15 \\
EmbodiedOcc++~\citep{wang2025embodiedoccplus} & 54.90 & 36.40 & 53.10 & 41.80 & 34.40 & 42.90 & 57.30 & 64.10 & 45.20 & 34.80 & 54.20 & 44.10 & 46.20 \\
SplatSSC~\citep{qian2026splatssc} & 62.83 & 49.10 & 59.00 & 48.30 & 38.80 & 47.40 & 62.40 & 67.00 & 49.50 & 42.60 & 60.70 & 45.40 & 51.83 \\
TGSFormer~\citep{qian2026tgsformer} & 64.42 & 54.20 & \textbf{61.30} & 50.50 & 41.30 & 49.50 & 64.50 & 69.30 & 52.40 & 47.10 & 63.00 & 48.80 & 54.73 \\
GPOcc~\citep{zhou2026gpocc} & 63.14 & 51.67 & 59.93 & 52.07 & 46.44 & 51.35 & 64.45 & 69.47 & 54.30 & 51.76 & 63.29 & 53.36 & 56.19 \\
\midrule
\textbf{ObsOcc (Ours)} & \textbf{66.96} & \textbf{59.23} & 60.51 & \textbf{57.61} & \textbf{53.16} & \textbf{57.20} & \textbf{69.04} & \textbf{76.02} & \textbf{60.40} & \textbf{56.59} & \textbf{69.23} & \textbf{60.10} & \textbf{61.74} \\
\bottomrule
\end{tabular}
\caption{Monocular 3D occupancy prediction on Occ-ScanNet.}
\label{tab:monocular-main}
\end{table*}

\begin{table*}[t]
\centering
\small
\begin{tabular}{@{}l@{\hspace{6pt}}|@{\hspace{6pt}}c@{\hspace{6pt}}|@{\hspace{6pt}}*{10}{c@{\hspace{6pt}}}c@{\hspace{6pt}}|@{\hspace{6pt}}c@{}}
\toprule
Method & IoU & \classheader{ceilingcolor}{Ceiling} & \classheader{floorcolor}{Floor} & \classheader{wallcolor}{Wall} & \classheader{windowcolor}{Window} & \classheader{chaircolor}{Chair} & \classheader{bedcolor}{Bed} & \classheader{sofacolor}{Sofa} & \classheader{tablecolor}{Table} & \classheader{tvcolor}{TV} & \classheader{furniturecolor}{Furniture} & \classheader{objectscolor}{Objects} & mIoU \\
\midrule
TPVFormer~\citep{huang2023tpvformer} & 35.88 & 1.62 & 30.54 & 12.03 & 13.22 & 35.47 & 51.39 & 49.79 & 25.63 & 3.60 & 43.15 & 16.23 & 25.70 \\
SurroundOcc~\citep{wei2023surroundocc} & 37.04 & 12.70 & 31.80 & 22.50 & 22.00 & 29.90 & 44.70 & 36.50 & 24.60 & 11.50 & 34.40 & 18.20 & 26.27 \\
GaussianFormer~\citep{huang2024gaussianformer} & 38.02 & 17.00 & 33.60 & 21.50 & 21.70 & 29.40 & 47.80 & 37.10 & 24.30 & 15.50 & 36.20 & 16.80 & 27.36 \\
EmbodiedOcc~\citep{wu2025embodiedocc} & 51.52 & 22.70 & 44.60 & 37.40 & 38.00 & 50.10 & 56.70 & 59.70 & 35.40 & 38.40 & 52.00 & 32.90 & 42.53 \\
EmbodiedOcc++~\citep{wang2025embodiedoccplus} & 52.20 & 27.90 & 43.90 & 38.70 & 40.60 & 49.00 & 57.90 & 59.20 & 36.80 & 37.80 & 53.50 & 34.10 & 43.60 \\
TGSFormer~\citep{qian2026tgsformer} & 54.42 & 31.00 & 39.90 & 39.90 & 32.70 & 52.00 & 66.10 & 53.00 & 47.30 & 38.70 & 59.60 & 37.90 & 45.29 \\
GPOcc~\citep{zhou2026gpocc} & 61.41 & 42.61 & 51.35 & 51.49 & 48.72 & 54.32 & 67.91 & 70.73 & 52.94 & \textbf{54.75} & 64.76 & 49.67 & 55.39 \\
\midrule
\textbf{ObsOcc (Ours)} & \textbf{63.31} & \textbf{45.37} & \textbf{54.90} & \textbf{52.34} & \textbf{49.55} & \textbf{56.36} & \textbf{69.22} & \textbf{72.94} & \textbf{55.53} & 53.14 & \textbf{66.55} & \textbf{52.38} & \textbf{57.12} \\
\bottomrule
\end{tabular}
\caption{Streaming 3D occupancy prediction on EmbodiedOcc-ScanNet.}
\label{tab:streaming-main}
\end{table*}

\subsection{Training Objectives}
Following GPOcc~\citep{zhou2026gpocc}, we use its weighted occupancy-and-depth objective, combining focal and Lovász losses~\citep{lin2017focal,berman2018lovasz}, semantic and geometric scaling losses~\citep{cao2022monoscene}, and a Huber depth term:
\begin{equation}
  \mathcal{L}
  =100\mathcal{L}_{\mathrm{focal}}
  +\mathcal{L}_{\mathrm{lovasz}}
  +\mathcal{L}_{\mathrm{sem}}
  +\mathcal{L}_{\mathrm{geo}}
  +0.2\mathcal{L}_{\mathrm{depth}}.
\end{equation}
With the single-frame predictor trained by this objective, the streaming update introduces no learnable parameters and requires neither sequence supervision nor back-propagation through time.

\section{Experiments}

\subsection{Experimental Setup}
\paragraph{Datasets and metrics.}
We evaluate single-view prediction on Occ-ScanNet~\citep{yu2024iso} and streaming prediction on EmbodiedOcc-ScanNet~\citep{wu2025embodiedocc}, following their standard splits and evaluation protocols. Occ-ScanNet provides an RGB image and a camera-aligned occupancy target for each sample, while EmbodiedOcc-ScanNet groups posed observations into sequences and evaluates the accumulated global scene prediction. Both benchmarks contain 11 occupied semantic classes and an empty class. We report geometric IoU after collapsing the occupied classes and mean IoU (mIoU) over the 11 semantic classes. All reported values are percentages.

\paragraph{Implementation details.}
We use $K=16$ depth queries per ray and VGGT~\citep{wang2025vggt} as the geometry backbone, following the data settings of GPOcc~\citep{zhou2026gpocc}. The final single-frame model is trained for 16 epochs. Streaming uses this checkpoint and requires no sequence training. Table~\ref{tab:ray-ablation} uses a common 10-epoch schedule for all decoder variants, while Table~\ref{tab:fusion-ablation} fixes the final frame predictor and changes only the persistent representation and update rule. Additional implementation and training details are provided in the supplementary material.

\subsection{Main Results}
\paragraph{Monocular occupancy.}
Table~\ref{tab:monocular-main} compares ObsOcc with published methods on Occ-ScanNet. ObsOcc achieves the best overall IoU and mIoU. Its gains over GPOcc cover both structural regions, including ceilings, walls, and windows, and object categories such as tables and furniture. Because final models are trained under different schedules, Table~\ref{tab:ray-ablation} separately isolates the decoder contribution under a common schedule.

\paragraph{Streaming occupancy.}
As shown in Table~\ref{tab:streaming-main}, the ObsOcc predictor with the training-free voxel update achieves the best overall IoU and mIoU on EmbodiedOcc-ScanNet. It also leads in every semantic class except TVs, showing that discarding frame Gaussians does not compromise the accumulated scene prediction. Since this table compares method-specific predictors, we examine the persistent representation under a fixed predictor in Table~\ref{tab:fusion-ablation}.

\paragraph{Qualitative results.}
Figure~\ref{fig:qualitative-mono} shows that the quantitative gains correspond to more coherent scene predictions. Compared with EmbodiedOcc and GPOcc, ObsOcc recovers broader wall and ceiling regions with fewer holes and clearer boundaries for foreground objects. These examples visually complement the Ray Decoder ablation by showing more complete occupied structures.

Figure~\ref{fig:qualitative-stream} visualizes the two persistent representations as observations accumulate. GPOcc-style Gaussian merging retains an expanding collection of overlapping primitives but does not explicitly record whether regions without primitives are empty or unknown. ObsOcc instead consolidates repeated observations at fixed voxel indices. Transparent voxels in its belief are predicted empty within accumulated update ranges, while voxels outside all past ranges remain unknown and unallocated.

\begin{table}[t]
\centering
\begin{tabular}{cccc|cc}
\toprule
Layers & SA & DCA & Pts. & IoU & mIoU \\
\midrule
-- & -- & -- & -- & 63.56 & 56.12 \\
2 & \checkmark & -- & -- & 64.55 & 57.25 \\
2 & -- & \checkmark & 4 & 65.32 & 59.17 \\
2 & \checkmark & \checkmark & 8 & 65.30 & 59.26 \\
2 & \checkmark & \checkmark & 4 & \textbf{65.95} & \textbf{59.63} \\
3 & \checkmark & \checkmark & 4 & 64.10 & 58.63 \\
\bottomrule
\end{tabular}
\caption{Ray Decoder ablation on Occ-ScanNet under a common 10-epoch schedule. SA and DCA denote ray self-attention and deformable cross-attention, while Layers and Pts. denote decoder depth and sampling points per feature level.}
\label{tab:ray-ablation}
\end{table}

\begin{table}[t]
\centering
\begin{tabular}{@{}l@{\hspace{8.4pt}}l@{\hspace{8.4pt}}l@{\hspace{4.2pt}}|@{\hspace{4.2pt}}r@{\hspace{8.4pt}}r@{}}
\toprule
Memory & Update & Range & IoU & mIoU \\
\midrule
Gaussian & Merge & -- & 59.02 & 54.60 \\
Voxel & Log Bayes & Endpoint + path & 62.96 & 56.78 \\
Voxel & Vote & Endpoint + path & 63.28 & 56.79 \\
Voxel & Dirichlet & Endpoint & 61.11 & 55.03 \\
Voxel & Dirichlet & Local volume & 61.25 & 56.47 \\
Voxel & Dirichlet & Endpoint + path & \textbf{63.31} & \textbf{57.12} \\
\bottomrule
\end{tabular}
\caption{Streaming update strategies using the same 16-epoch ObsOcc predictor. All updates are training-free.}
\label{tab:fusion-ablation}
\end{table}

\subsection{Ablation Studies}
\paragraph{Ray Decoder.}
Table~\ref{tab:ray-ablation} compares decoder variants under an identical 10-epoch schedule. The first row retains the same backbone, ray lifting, Gaussian aggregation, and objectives, but uses GPOcc-style independent decoding. Ray self-attention consistently improves this baseline, while deformable cross-attention provides the larger gain by retrieving query-specific multi-scale context. Combining them gives the best result. Additional sampling points bring no benefit, and increasing the decoder depth degrades both metrics. We therefore use the compact two-layer configuration.

\paragraph{Streaming update.}
We next hold the frame predictor fixed and vary only streaming fusion. As shown in Table~\ref{tab:fusion-ablation}, every voxel-aligned update outperforms GPOcc-style Gaussian merging. Within the Dirichlet formulation, endpoint-and-path updates outperform both endpoint-only updates and updates over the full valid local prediction volume. These results support selectively extending the update range along camera-to-endpoint paths. With this update range fixed, soft accumulation further improves accuracy over hard voting.

\subsection{Persistent-State Analysis}
\begin{figure}[t]
  \centering
  \includegraphics[width=\linewidth]{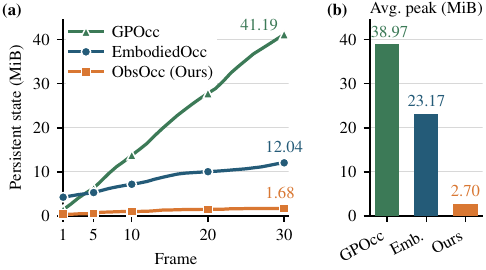}
  \caption{Persistent-state memory comparison. (a) Growth on scene0089\_00. (b) Average per-scene peak over all 137 test scenes. GPOcc uses Gaussian merging, EmbodiedOcc uses Gaussian refinement, and ObsOcc uses sparse voxel beliefs.}
  \label{fig:parameter-growth}
\end{figure}

Figure~\ref{fig:parameter-growth}(a) compares persistent-state growth on the same 30-frame sequence. EmbodiedOcc allocates a global Gaussian state for the initially unknown scene and refines it across observations, while GPOcc retains sparse frame primitives through merging. ObsOcc instead allocates a voxel belief only when the voxel first enters an update range. Its state is linear in the number of distinct allocated voxels, and growth slows as scene coverage saturates. Figure~\ref{fig:parameter-growth}(b) extends the comparison to all test scenes. ObsOcc uses 14.4$\times$ less persistent state than GPOcc and 8.6$\times$ less than EmbodiedOcc. Additionally, mean per-scene total peak GPU memory is 22.29~GiB for GPOcc and 5.70~GiB for ObsOcc, since ObsOcc avoids reaggregating all accumulated Gaussians at each step.

\section{Conclusion}
We presented ObsOcc, an observation-structured framework that carries the organization of each camera observation from monocular Gaussian decoding into streaming mapping. The Ray Decoder treats geometry-anchored candidates from each pixel as a Gaussian query group, allowing related queries to interact while retrieving query-specific multi-scale image features. For streaming, decoded Gaussians remain transient: categorical predictions and their endpoint-and-path update range form a voxel observation that updates a sparse, fixed-grid Dirichlet belief without additional training. This design provides exact cross-frame correspondence, avoids persistent Gaussian memory, and keeps supported empty space distinct from unknown regions. Experiments on Occ-ScanNet and EmbodiedOcc-ScanNet establish state-of-the-art performance.

\section*{Acknowledgments}
This work was supported by the New Generation Artificial Intelligence-National Science and Technology Major Project (No. 2025ZD0124201), the Key Research and Development Program of Shaanxi Province of China (No. 2026NC-YBXM-400), the Fundamental Research Funds for the Central Universities, and the Postdoctoral Fellowship Program (Grade B) of China Postdoctoral Science Foundation (No. GZB20260437).

\bibliography{aaai2027}

\appendix
\setcounter{secnumdepth}{2}
\setcounter{dbltopnumber}{2}
\renewcommand{\dbltopfraction}{0.95}

\newcommand{\classcolorbox}[1]{%
  \begingroup
  \setlength{\fboxsep}{0pt}%
  \setlength{\fboxrule}{0.3pt}%
  \leavevmode
  \rlap{\raisebox{0pt}[0pt][0pt]{\fbox{\phantom{\rule{1.6ex}{1.6ex}}}}}%
  \textcolor{#1}{\rule{1.6ex}{1.6ex}}%
  \endgroup
}

\twocolumn[{
  \vspace*{0.25in}
  \centering
  {\LARGE\bfseries Supplementary Material\par}
  \vspace{1.15in}
}]

This supplementary material provides implementation details and further
analyses of \method. Section~\ref{sec:implementation} describes the model and
training configuration. Section~\ref{sec:streaming} details the streaming
mapping procedure. Section~\ref{sec:protocol} specifies the evaluation and
persistent-state measurement protocols. Section~\ref{sec:additional-results}
reports additional streaming ablations, Section~\ref{sec:qualitative} presents
qualitative results, and Section~\ref{sec:limitations} discusses limitations
and future work.

\section{Implementation Details}
\label{sec:implementation}

\subsection{Model Configuration}

Except for the Ray Decoder, the model configuration follows GPOcc.
The monocular predictor takes a $480\times640$ RGB image and uses the pretrained
VGGT-1B model as its geometry backbone. We optimize the VGGT aggregator and a
copied DPT head, while the remaining VGGT components are frozen or removed. The
DPT head provides both the dense feature map used by the Ray Lifter and a
four-level feature pyramid used by the Ray Decoder. The lifted feature and every
decoder query have 256 dimensions.

For each of the $H\times W$ locations in the lifted feature map, the Ray Lifter
constructs $K=16$ depth hypotheses. This produces $HWK$ Gaussian queries before
opacity filtering. The decoder keeps their lifted centers fixed and predicts
three scales, a four-dimensional quaternion for rotation, one opacity, and
semantic logits for the 11 occupied classes. The empty score is computed from
aggregated occupancy as in Eq.~\eqref{eq:voxel-pred}. Scales are restricted
to $[0.01,0.08]$~m, and Gaussians with opacity below 0.01 are excluded from
aggregation. Monocular occupancy is evaluated on a $60\times60\times36$ grid
with $0.08$-m voxels.

\subsection{Ray Decoder}

The final Ray Decoder contains two layers with eight attention heads. Each layer
applies non-causal self-attention independently to the 16 queries of every ray,
followed by deformable cross-attention and a feed-forward network. All three
blocks use residual addition followed by layer normalization. The feed-forward
network has a hidden dimension of 512 and uses ReLU activation.

Deformable cross-attention reads four DPT feature levels and samples four points
from each level. Every query predicts its own two-dimensional offsets and
attention weights around the image projection of its fixed Gaussian center.
Feature values at fractional locations are obtained by bilinear sampling. The
initial query is the sum of a linear projection of the lifted pixel feature and
a learned depth-bin embedding. No additional three-dimensional positional MLP
is used. After the second decoder layer, a two-layer MLP with a 256-dimensional
hidden layer and ReLU activation predicts the Gaussian attributes listed above.

\subsection{Training Configuration}

We apply random color changes during training. Pixel brightness is shifted by at
most 8 intensity levels, while contrast and saturation are scaled by factors
sampled from $[0.8,1.2]$. Hue is shifted by at most 4 levels. Each transformation
is applied with probability
0.5. No random resizing or cropping is used. The 16-epoch final checkpoint is
used for streaming without sequence training or back-propagation through time.
The first row of the main-paper Ray Decoder ablation is our local GPOcc
reproduction under the 10-epoch schedule shared by all variants. Its 63.56 IoU
and 56.12 mIoU closely match the reported 63.14 and 56.19.

\begin{table}[t]
  \centering
  \small
  \caption{Training configuration.}
  \label{tab:training-config}
  \begin{tabular}{@{}ll@{}}
    \toprule
    Configuration & Value \\
    \midrule
    Optimizer & AdamW \\
    Base learning rate & $2\times10^{-4}$ \\
    Backbone learning rate & $2\times10^{-5}$ \\
    Weight decay & 0.01 \\
    LR schedule & Cosine decay to $10^{-6}$ \\
    Warmup & 1,000 iterations from $10^{-6}$ \\
    Training schedule & 16 epochs \\
    Batch size & 6 (1 per GPU) \\
    Gradient accumulation & 1 \\
    Gradient clipping & 1.0 \\
    Mixed precision & Disabled \\
    Backbone checkpointing & Enabled \\
    Random seed & 1 \\
    Hardware & 6$\times$ RTX 3090 (24 GiB) \\
    Training time & Approximately 72 hours \\
    \bottomrule
  \end{tabular}
\end{table}

\section{Streaming Mapping Details}
\label{sec:streaming}

\subsection{Voxel Observation and Update Range}

For frame $t$, we transform the decoded Gaussians from camera to world
coordinates and aggregate them on the fixed scene grid. This produces a
categorical distribution $\mathbf{p}_t(v)$ and a validity mask $\mathcal{A}_t$
over voxels covered by the local frame prediction. We define the endpoint set as
\begin{equation}
  \mathcal{E}_t=
  \left\{v\in\mathcal{A}_t\mid
  \arg\max_c p_t(c\mid v)\neq \text{empty}\right\}.
\end{equation}
The camera center and every endpoint are converted to indices in the same world
grid. We then apply three-dimensional digital differential analysis (DDA) from
the camera to each endpoint and take the union of all traversed voxels and
endpoints. Traversed indices outside the scene grid or $\mathcal{A}_t$ are
discarded.

Every endpoint is traversed independently. A path therefore does not terminate
when it crosses another predicted occupied voxel, which retains multiple
occupied intervals and the completed space between them. Repeated indices from
different paths are deduplicated, so each voxel receives at most one update per
frame. DDA determines only the update range, leaving the original
distributions $\mathbf{p}_t(v)$ of traversed voxels unchanged. If no occupied endpoint is predicted, the update range is empty
and the frame does not modify the persistent map. For efficiency, we implement
batched DDA ray traversal as a fused CUDA operator. This changes only execution
efficiency and leaves the update semantics unchanged.

\subsection{Dirichlet Update and Sparse Storage}

The persistent state is a sparse mapping from voxel indices to $(C+1)$-class
Dirichlet concentration vectors. A row is allocated only when its voxel first
enters an update range. For every unique $v\in\mathcal{S}_t$, we add the complete
frame distribution $\mathbf{p}_t(v)$ with unit weight, and endpoints and traversed
voxels use the same update. A newly allocated row therefore contains its first
frame distribution, while an existing row accumulates it with previous
observations. Normalization gives the categorical belief, and its maximum gives
the map label. Because every frame contributes one soft count, a transient
incorrect prediction can be outweighed by consistent observations from other
frames.

The first soft count initializes a newly allocated voxel. For subsequent
observations, the additive rule admits a direct probabilistic interpretation.
Assume a static per-voxel categorical distribution, exact voxel correspondence,
and frame observations that are conditionally independent given that
distribution. We treat each prediction $\mathbf{p}_t(v)$ as one unit of
fractional categorical count. For $\boldsymbol{\theta}_v\in\Delta^C$, its
contribution has the form
\begin{equation}
  L_t(\boldsymbol{\theta}_v)
  \propto
  \prod_{c=0}^{C}\theta_{v,c}^{\,p_{t,c}(v)}.
\end{equation}
Given the preceding belief
$q_{t-1}(\boldsymbol{\theta}_v)=
\operatorname{Dir}(\boldsymbol{\theta}_v;
\boldsymbol{\eta}_{t-1}(v))$, conjugacy gives
\begin{equation}
  \begin{aligned}
  q_t(\boldsymbol{\theta}_v)
  &\propto q_{t-1}(\boldsymbol{\theta}_v)
  L_t(\boldsymbol{\theta}_v)\\
  &=\operatorname{Dir}\!\left(
  \boldsymbol{\theta}_v;
  \boldsymbol{\eta}_{t-1}(v)+\mathbf{p}_t(v)\right).
  \end{aligned}
\end{equation}
Under this fractional-count model, the implemented additive rule has the
Dirichlet-conjugate form, and normalization yields its categorical estimate.

Internally, an allocated voxel whose empty component is maximal represents
supported empty space. An unallocated voxel has no concentration vector and
remains unknown. The benchmark interface expects a dense grid over only the
$C+1$ evaluated classes and has no unknown label. We therefore serialize
unallocated voxels as empty only when exporting the final class grid. This does
not allocate or update them in the persistent state.

\subsection{Complete Procedure}
{
  \small
  \hrule
  \smallskip
  \textbf{Algorithm 1: Training-free streaming voxel-belief update}\par
  \smallskip
  \hrule
  \smallskip
  \newcommand{\algnum}[1]{\makebox[1.7em][l]{\textbf{#1:}}}
  \textbf{Input:} frame Gaussians $\mathcal{G}_t$, camera pose $\mathbf{T}_t$,
  camera center $\mathbf{o}_t$,
  fixed grid $\mathcal{V}^g$, sparse belief $\mathcal{M}_{t-1}$\par
  \algnum{1}\quad
  $\mathbf{p}_t,\mathcal{A}_t\leftarrow
  \operatorname{Voxelize}(\mathbf{T}_t\mathcal{G}_t,\mathcal{V}^g)$\par
  \algnum{2}\quad discard $\mathcal{G}_t$\par
  \algnum{3}\quad
  $\mathcal{E}_t\leftarrow
  \{v\in\mathcal{A}_t\mid\arg\max_c p_t(c\mid v)\neq\text{empty}\}$\par
  \algnum{4}\quad $\mathcal{S}_t\leftarrow\mathcal{E}_t$\par
  \algnum{5}\quad \textbf{for each} $e\in\mathcal{E}_t$ \textbf{do}\par
  \algnum{6}\qquad
  $\mathcal{S}_t\leftarrow\mathcal{S}_t\cup
  (\operatorname{DDA}(\mathbf{o}_t,e)\cap\mathcal{A}_t)$\par
  \algnum{7}\quad \textbf{end for}\par
  \algnum{8}\quad \textbf{for each unique} $v\in\mathcal{S}_t$ \textbf{do}\par
  \algnum{9}\qquad allocate $\mathcal{M}(v)$ if absent\par
  \algnum{10}\qquad $\mathcal{M}(v)\leftarrow\mathcal{M}(v)+\mathbf{p}_t(v)$\par
  \algnum{11}\quad \textbf{end for}\par
  \smallskip
  \hrule
}

\section{Experimental Protocol}
\label{sec:protocol}

\subsection{Datasets and Metrics}

We select Occ-ScanNet and EmbodiedOcc-ScanNet because they provide established
protocols for single-frame and streaming indoor occupancy, respectively. Both
benchmarks use the same occupied semantic classes and an empty class, allowing
us to evaluate the two stages of ObsOcc under an aligned semantic taxonomy. We
follow the official data splits and valid masks of both benchmarks.

Let $\mathrm{TP}_{\mathrm{occ}}$, $\mathrm{FP}_{\mathrm{occ}}$, and
$\mathrm{FN}_{\mathrm{occ}}$ denote voxel counts after collapsing all occupied
semantic classes. Geometric occupancy IoU is
\begin{equation}
  \mathrm{IoU}_{\mathrm{occ}}=
  \frac{\mathrm{TP}_{\mathrm{occ}}}
  {\mathrm{TP}_{\mathrm{occ}}+\mathrm{FP}_{\mathrm{occ}}+
   \mathrm{FN}_{\mathrm{occ}}}.
\end{equation}
For each of the $C$ occupied semantic classes, indexed by $c$, we compute
\begin{equation}
  \mathrm{IoU}_{c}=
  \frac{\mathrm{TP}_{c}}
  {\mathrm{TP}_{c}+\mathrm{FP}_{c}+\mathrm{FN}_{c}},
  \qquad
  \mathrm{mIoU}=\frac{1}{C}\sum_{c=1}^{C}\mathrm{IoU}_{c}.
\end{equation}
All counts use the benchmark valid mask. Occupancy IoU measures geometric
completion independently of semantic labels, whereas mIoU measures
class-balanced semantic accuracy. We report both because they are the official
metrics of the two benchmarks and permit direct comparison with published
methods.

\subsection{Persistent-State Measurement}

We measure only scene-dependent tensors retained across frames. Model weights,
current-frame predictions, intermediate activations, and evaluation buffers are
excluded. For GPOcc Gaussian merging, the state comprises the retained Gaussian
means, scales, rotations, opacities, and semantic values. For EmbodiedOcc
Gaussian refinement, it includes the globally initialized and subsequently
refined Gaussian tensors, instance features, and validity mask. For ObsOcc, it
contains the sparse voxel indices
and their Dirichlet concentration vectors. We compute memory from each tensor's
element count and data type and report MiB.

All methods process the same ordered 30-frame sequence, and state is measured
after every frame update. The persistent-state figure in the main paper reports
these curves for scene0089\_00. For the all-scene comparison in the main paper,
we take the maximum state within each sequence and average these per-scene peaks
over all 137 test scenes.

\subsection{Streaming Update Baselines}
\label{sec:streaming-update-baselines}

Log Bayes and Vote use the same fixed frame predictor, endpoint-and-path
update range $\mathcal{S}_t$, and evaluation protocol as the corresponding
Dirichlet baseline in Table~\ref{tab:fusion-ablation} of the main paper. For each updated voxel
$v\in\mathcal{S}_t$, let $p_{t,c}(v)$ denote the frame probability of class $c$,
including empty.

\paragraph{Log Bayes.}
We accumulate prior-corrected categorical log-probabilities,
\begin{equation}
  \ell_{t,c}(v)=\ell_{t-1,c}(v)+\log\frac{p_{t,c}(v)}{\pi_c},
\end{equation}
with $\ell_{0,c}(v)=\log\pi_c$. The prior $\boldsymbol{\pi}$ is obtained by
applying softmax to logits of one for empty and zero for occupied classes.
A class-independent offset is subtracted after each update for numerical
stability. The predicted class is $\arg\max_c\ell_{t,c}(v)$.

\paragraph{Vote.}
Let $\hat{c}_t(v)=\arg\max_k p_{t,k}(v)$ be the frame prediction.
Each frame contributes one vote to this class,
\begin{equation}
  n_{t,c}(v)=n_{t-1,c}(v)
  +\mathbf{1}[c=\hat{c}_t(v)].
\end{equation}
All class counts start at $10^{-6}$, and the predicted class is
$\arg\max_c n_{t,c}(v)$. Voxels outside $\mathcal{S}_t$ retain their previous
state under both rules.

\section{Additional Ablations}
\label{sec:additional-results}

\subsection{Streaming Mapping}

Table~\ref{tab:empty-iou} reports empty-class IoU and the number of voxel
updates for the streaming configurations in Table~\ref{tab:fusion-ablation}.
Empty IoU is the intersection over union between predicted and ground-truth
empty voxels within the valid mask, with ignore labels excluded. Unknown is an
internal allocation state, not a benchmark class. Unallocated voxels are
materialized only for the final dense output. Under the same endpoint-and-path range,
Dirichlet accumulation performs best among the three voxel updates, showing the
benefit of retaining soft categorical predictions across views. Endpoint-only
updates leave camera-to-surface free space unsupported. Updating the full local
volume slightly improves empty-space recovery but reduces occupied IoU and
semantic mIoU while roughly doubling the updated voxels. Endpoint-and-path
updates provide the best overall balance. With sparse allocation, 59.6\% of the
global grid remains unallocated after 30 frames on average. These voxels
instantiate no persistent belief parameters and incur no persistent-state memory.

\begin{table}[!ht]
  \centering
  \small
  \setlength{\tabcolsep}{2.0pt}
  \begin{tabular}{lll|cc}
    \toprule
    Memory & Update & Range & Vox./frame & Empty IoU \\
    \midrule
    Gaussian & Merge & -- & -- & 88.93 \\
    Voxel & Log Bayes & Endpoint + path & 7,405 & 89.12 \\
    Voxel & Vote & Endpoint + path & 7,405 & 89.31 \\
    Voxel & Dirichlet & Endpoint & 2,821 & 87.68 \\
    Voxel & Dirichlet & Local volume & 14,419 & \textbf{89.76} \\
    Voxel & Dirichlet & Endpoint + path & 7,405 & 89.50 \\
    \bottomrule
  \end{tabular}
  \caption{Empty-class IoU for the streaming configurations in the main-paper
  ablation. Vox./frame is the mean number of unique voxels updated per frame.
  Empty IoU values are percentages and use the benchmark valid mask.}
  \label{tab:empty-iou}
\end{table}

\subsection{Endpoint Selection Sensitivity}

We select a voxel $v$ as an endpoint when its most probable class is occupied
and its occupancy score satisfies $\alpha_t(v)\geq\tau$. The original argmax
rule applies no score threshold. Endpoint
precision and recall are computed against occupied ground-truth voxels within
the valid local volume and aggregated over all frames and scenes. Table~\ref{tab:endpoint-sensitivity}
shows the expected trade-off: stricter selection removes some false-positive
endpoints but misses more occupied endpoints. Mapping accuracy changes only
slightly over the tested range, indicating that the update is stable under
moderate variations in endpoint selection.

\begin{table}[!ht]
  \centering
  \small
  \setlength{\tabcolsep}{6.0pt}
  \begin{tabular}{lrrrr}
    \toprule
    Selection & End. P & End. R & $\Delta$IoU & $\Delta$mIoU \\
    \midrule
    Argmax & 76.20 & 68.99 & 0.00 & 0.00 \\
    $\tau=0.3$ & 76.43 & 68.22 & $-0.06$ & $-0.01$ \\
    $\tau=0.5$ & 76.92 & 66.51 & $-0.24$ & $-0.06$ \\
    $\tau=0.7$ & 77.55 & 64.00 & $-0.57$ & $-0.17$ \\
    \bottomrule
  \end{tabular}
  \caption{Sensitivity to endpoint selection on EmbodiedOcc-ScanNet. Endpoint
  precision and recall are percentages, while mapping changes are percentage points
  relative to the original argmax rule.}
  \label{tab:endpoint-sensitivity}
\end{table}

We compare GPOcc and ObsOcc because they can share the same frame predictor,
isolating the cost of streaming mapping. Methods with separately trained
temporal predictors are excluded from the runtime comparison.

\begin{table}[!ht]
  \centering
  \small
  \setlength{\tabcolsep}{6.0pt}
  \begin{tabular}{lcc}
    \toprule
    Method & Mapping (ms) $\downarrow$ & FPS $\uparrow$ \\
    \midrule
    GPOcc & 15.72 & 2.38 \\
    \textbf{ObsOcc (Ours)} & \textbf{8.62} & \textbf{2.42} \\
    \bottomrule
  \end{tabular}
  \caption{Streaming efficiency on EmbodiedOcc-ScanNet with the same monocular
  predictor, measured on one RTX 3090.}
  \label{tab:mapping-efficiency}
\end{table}

Results are averaged over all 30-frame scenes. ObsOcc reduces mapping latency
from 15.72 to 8.62 ms. The end-to-end FPS gain is smaller because the shared
monocular predictor dominates runtime.

\subsection{Empty/Unknown Proxy Evaluation}
\label{sec:empty-unknown-proxy}

We evaluate the final maps of all 137 EmbodiedOcc-ScanNet test scenes after
30 frames, using the benchmark valid masks. The reference takes GT occupied
voxels within each frame's local volume as endpoints and unions their
camera-to-endpoint DDA paths across frames. Paths use the mapper's coordinate
convention and continue through nearer occupied voxels. Proxy empty comprises
supported nonoccupied voxels, while proxy unknown comprises unsupported voxels.
Predicted empty requires an allocated voxel whose fused argmax is empty,
and predicted unknown requires an unallocated voxel.
Table~\ref{tab:empty-unknown-proxy} reports agreement
with this GT-endpoint path-support reference.

\begin{table}[!ht]
  \centering
  \small
  \setlength{\tabcolsep}{6.0pt}
  \begin{tabular}{llc}
    \toprule
    Proxy state & Predicted state & IoU \\
    \midrule
    Empty & Allocated empty & 80.04 \\
    Unknown & Unallocated & 86.82 \\
    \bottomrule
  \end{tabular}
  \caption{Empty/unknown agreement with the GT-endpoint path-support proxy.}
  \label{tab:empty-unknown-proxy}
\end{table}

\subsection{GT-Occupied State Decomposition}
\label{sec:occupied-state-decomposition}

We inspect internal allocation before dense export for all 2,536,695 valid
GT-occupied voxels in the 137 final maps. Table~\ref{tab:occupied-state-decomposition}
separates correctly occupied predictions, allocated-empty errors, and
unallocated voxels. Fractions use all valid GT-occupied voxels as the denominator. Dense benchmark export maps the latter
two states to empty, yielding a combined occupancy false-negative rate of 18.15\%.

\begin{table}[!ht]
  \centering
  \small
  \setlength{\tabcolsep}{6.0pt}
  \begin{tabular}{lcc}
    \toprule
    Final map state & Voxels & Fraction (\%) \\
    \midrule
    Allocated occupied & 2,076,218 & 81.85 \\
    Allocated empty & 229,168 & 9.03 \\
    Unallocated & 231,309 & 9.12 \\
    \bottomrule
  \end{tabular}
  \caption{Final map states of valid GT-occupied voxels across 137 scenes.}
  \label{tab:occupied-state-decomposition}
\end{table}

\subsection{Camera-Pose Perturbations}
\label{sec:pose-perturbations}

We perturb mapping poses in frames 2--30 of each test scene, with the first
frame fixed. Translation noise is independent zero-mean Gaussian noise with
0.02-m standard deviation per world-coordinate axis. A Gaussian rotation vector
with 1-degree standard deviation per component is exponentiated and
right-composed with the camera orientation about its center. The perturbed
poses transform frame Gaussians and set DDA origins.
Table~\ref{tab:pose-perturbations} shows that prediction accuracy remains
robust under the tested independent pose jitter, with only modest decreases
in IoU and mIoU.

\begin{table}[!ht]
  \centering
  \small
  \setlength{\tabcolsep}{6.0pt}
  \begin{tabular}{lc@{\hspace{35pt}}c@{\hspace{29pt}}}
    \toprule
    Mapping poses & IoU & mIoU \\
    \midrule
    Provided & 63.31 & 57.12 \\
    Perturbed & 61.31\rlap{\,\scriptsize\textcolor{black!55}{$-2.00$}} & 54.95\rlap{\,\scriptsize\textcolor{black!55}{$-2.17$}} \\
    \bottomrule
  \end{tabular}
  \caption{Pose perturbation results under independent translation and rotation noise.}
  \label{tab:pose-perturbations}
\end{table}

\section{Qualitative Results}
\label{sec:qualitative}

\subsection{Streaming Occupancy}

\begin{figure*}[t]
  \centering
  \setlength{\tabcolsep}{1.2pt}
  \begin{tabular}{ccccc}
    Frame 11 & Frame 12 & Frame 14 & Frame 15 & \\
    \includegraphics[width=0.18\textwidth]{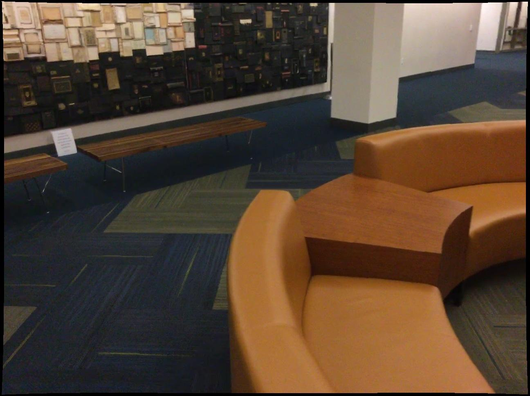} &
    \includegraphics[width=0.18\textwidth]{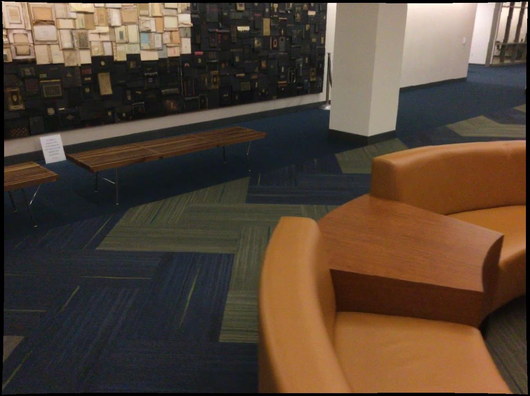} &
    \includegraphics[width=0.18\textwidth]{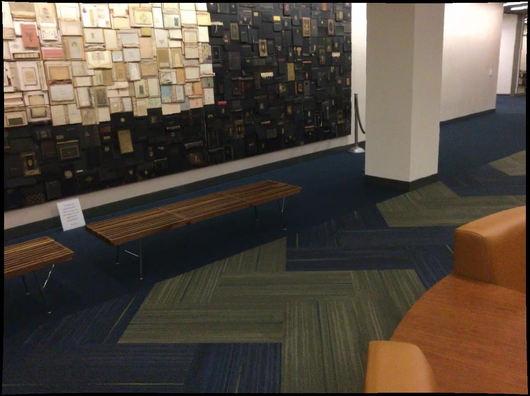} &
    \includegraphics[width=0.18\textwidth]{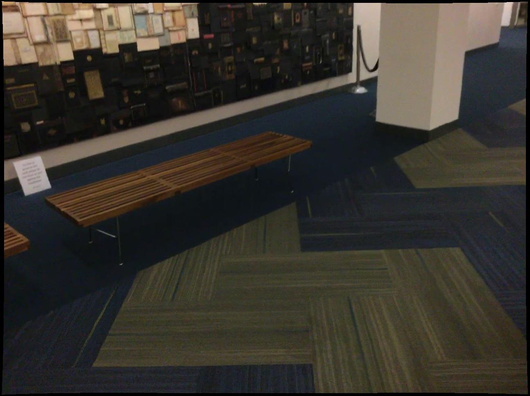} & \\
    & & & & Ground Truth \\
    \includegraphics[width=0.18\textwidth]{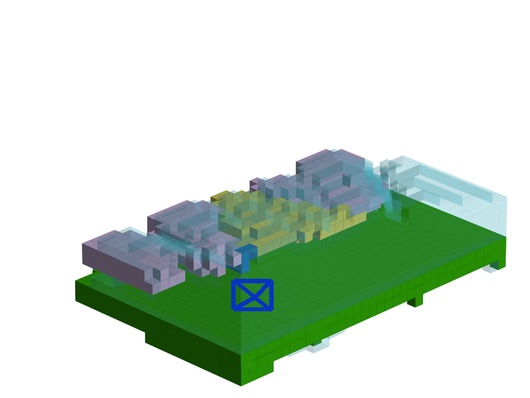} &
    \includegraphics[width=0.18\textwidth]{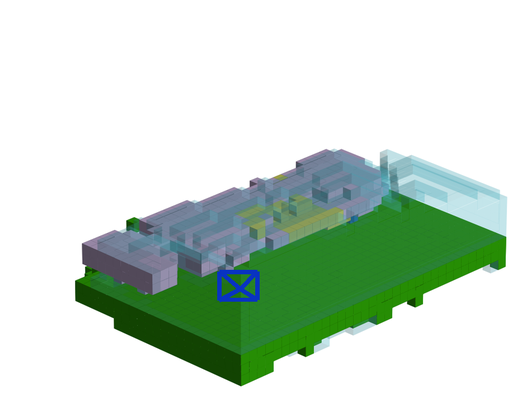} &
    \includegraphics[width=0.18\textwidth]{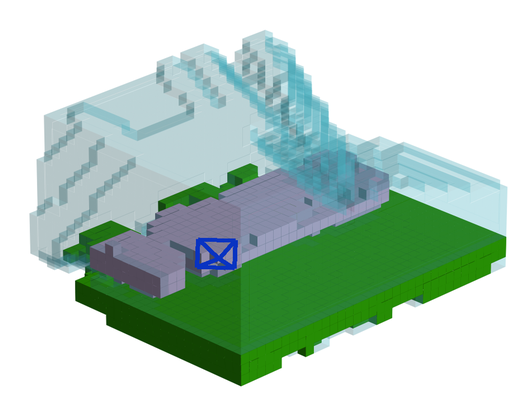} &
    \includegraphics[width=0.18\textwidth]{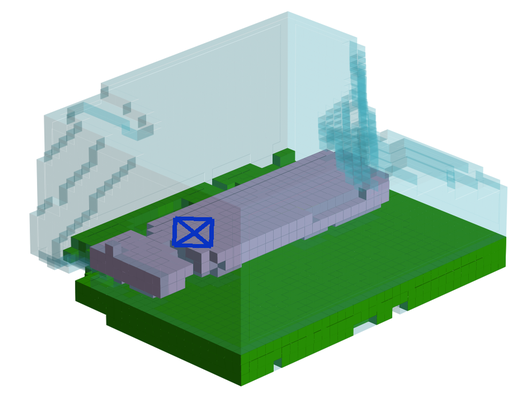} &
    \includegraphics[width=0.18\textwidth]{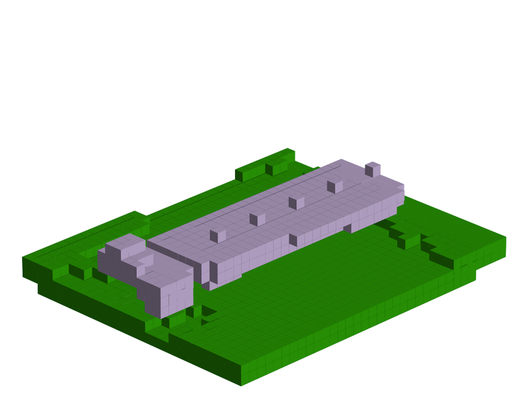}
  \end{tabular}
  \caption{Temporal correction by Dirichlet fusion. The top row shows RGB
  observations over time, and the bottom row shows the corresponding occupancy
  beliefs and ground truth. Repeated observations correct the bench label from
  \classcolorbox{chaircolor} chair to \classcolorbox{objectscolor} objects.
  Translucent light blue denotes observed empty space.}
  \label{fig:supp-streaming}
\end{figure*}

Figure~\ref{fig:supp-streaming} illustrates how temporal accumulation corrects
a transient semantic error. At Frame 11, the highlighted bench is assigned to
the \classcolorbox{chaircolor} chair class. Subsequent views repeatedly assign
more probability to the \classcolorbox{objectscolor} objects class, causing the
normalized Dirichlet belief to change gradually. By Frame 15, the accumulated label agrees with the ground truth.
This example directly visualizes the soft-consensus behavior described in
Section~\ref{sec:streaming}.

\subsection{Failure Cases}

\begin{figure*}[t]
  \centering
  \setlength{\tabcolsep}{1.5pt}
  \begin{tabular}{cccc}
    Input & Ground Truth & GPOcc & ObsOcc \\
    \includegraphics[width=0.19\textwidth]{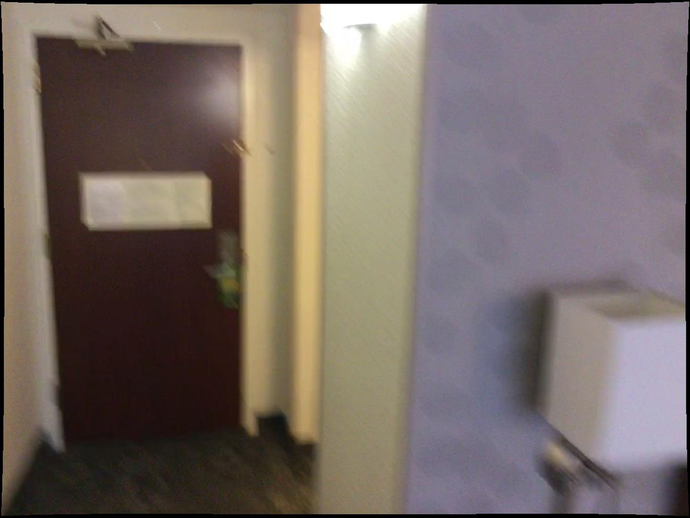} &
    \includegraphics[width=0.19\textwidth]{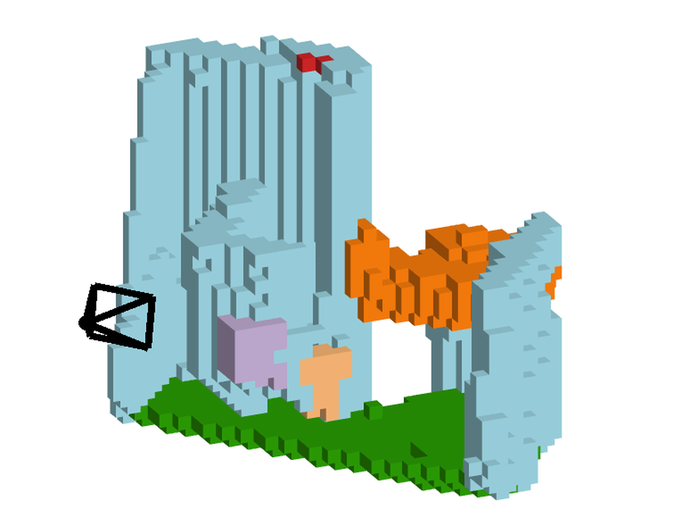} &
    \includegraphics[width=0.19\textwidth]{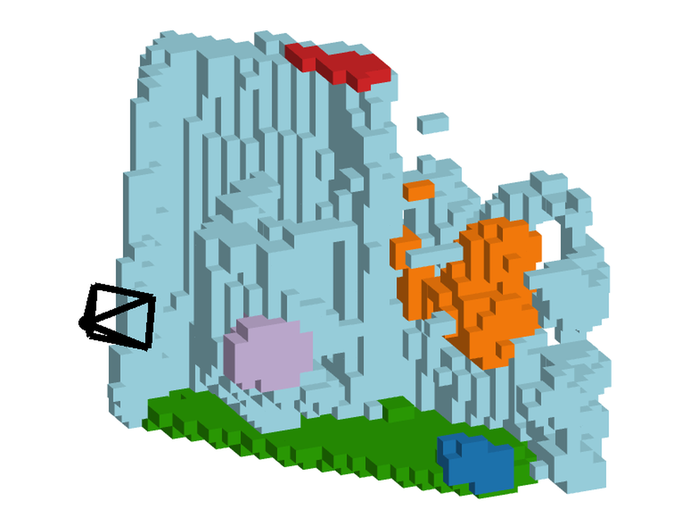} &
    \includegraphics[width=0.19\textwidth]{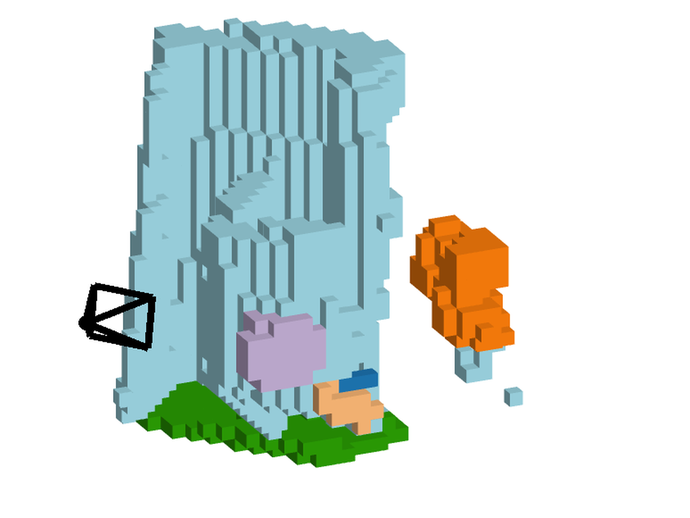} \\
    \includegraphics[width=0.19\textwidth]{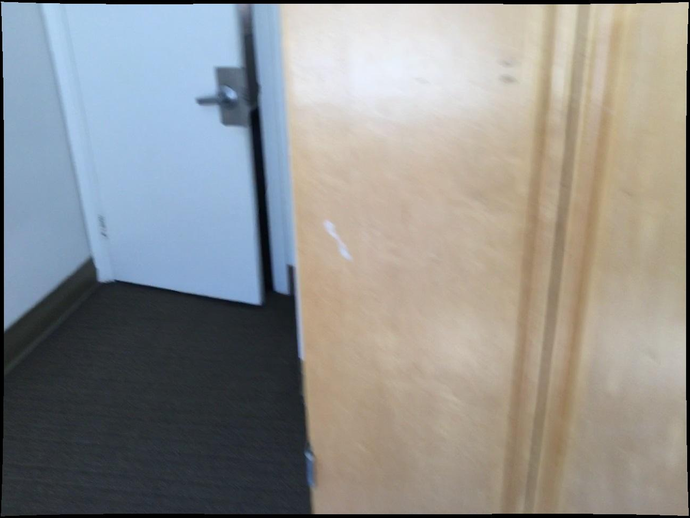} &
    \includegraphics[width=0.19\textwidth]{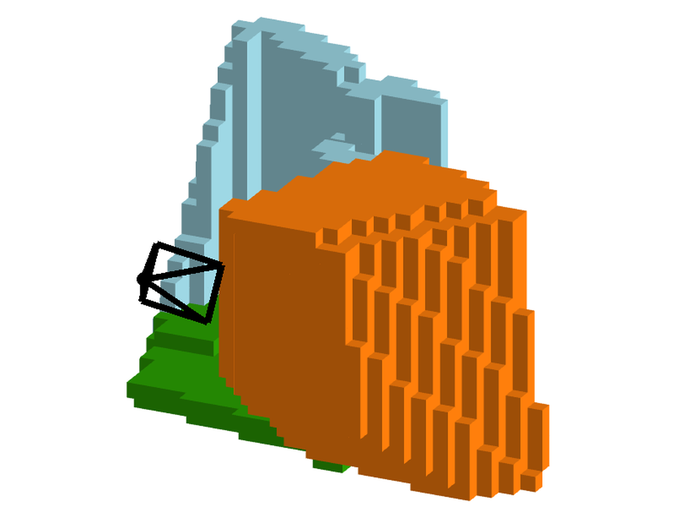} &
    \includegraphics[width=0.19\textwidth]{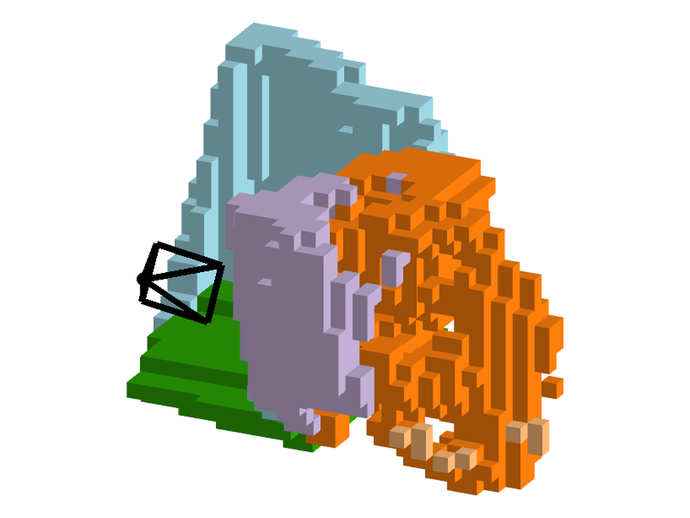} &
    \includegraphics[width=0.19\textwidth]{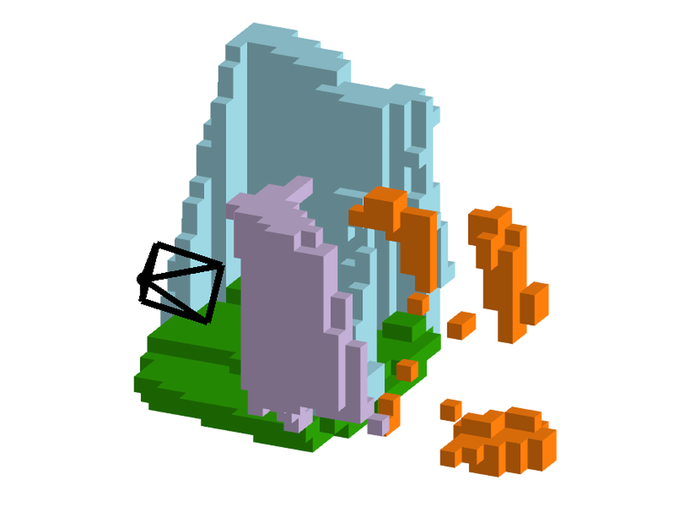} \\
    \includegraphics[width=0.19\textwidth]{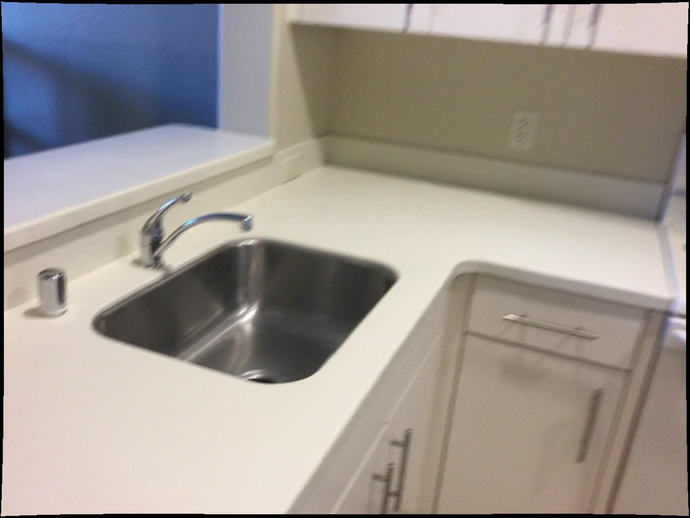} &
    \includegraphics[width=0.19\textwidth]{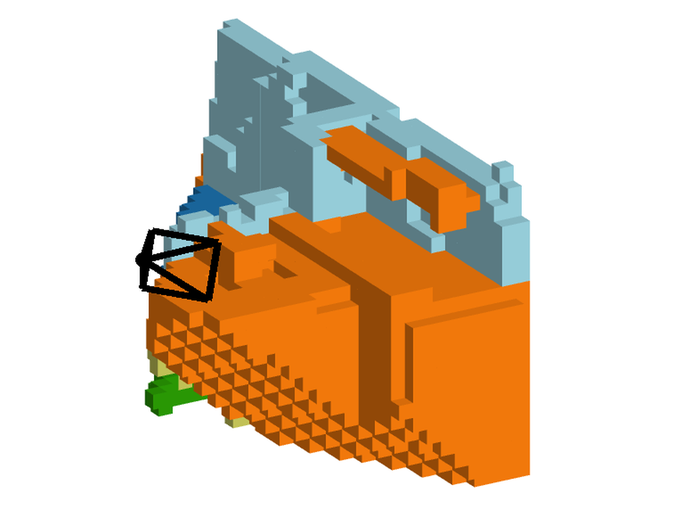} &
    \includegraphics[width=0.19\textwidth]{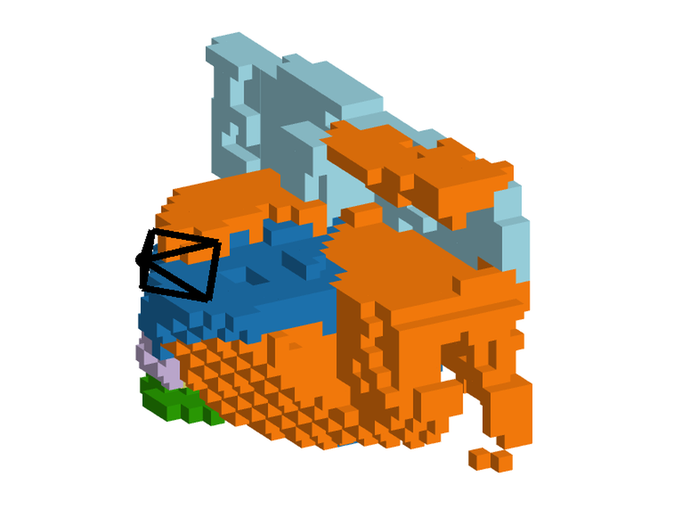} &
    \includegraphics[width=0.19\textwidth]{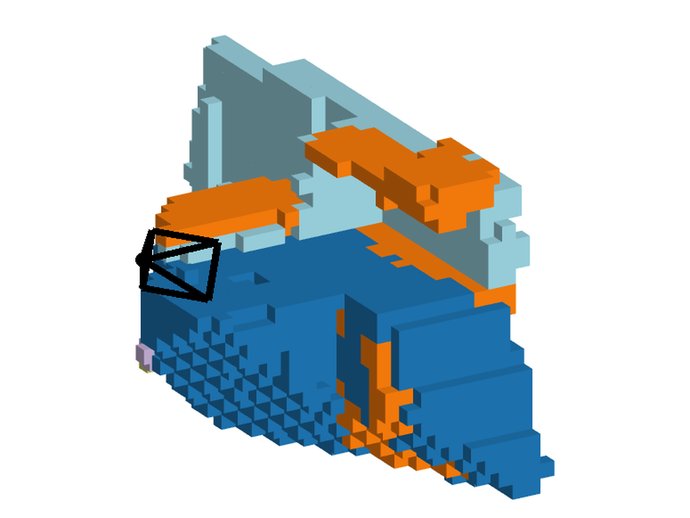}
  \end{tabular}
  \caption{Representative monocular failure cases. From top to bottom,
  \method{} under-completes the observed scene, fragments a cabinet, and
  misclassifies the sink cabinet as a table.}
  \label{fig:supp-failure}
\end{figure*}

These failures originate in the monocular predictor. In the first row, limited
visual context coincides with severe geometric under-completion. In the second,
a close-range cabinet is reconstructed as disconnected occupied components. In
the third, similar scene geometry leads to confusion between the sink cabinet
and a table. Streaming fusion can suppress transient disagreements across
frames, but cannot recover geometry or semantics that the monocular predictor
misses consistently.

\section{Limitations and Future Work}
\label{sec:limitations}

\paragraph{Static scenes.}
The current Dirichlet update assumes a predominantly static scene. Although
repeated observations can correct transient prediction errors, accumulated
beliefs may adapt slowly after objects move. Temporal decay or change-aware
updates may enable faster adaptation to dynamic environments.

\paragraph{Prediction-dependent update range.}
The update range is constructed from predicted occupied endpoints and their
camera-to-endpoint paths. Consequently, false-positive endpoints may introduce
incorrect empty updates along their paths, while missed endpoints leave the
corresponding paths unsupported. Table~\ref{tab:endpoint-sensitivity} shows that
the current update remains stable under moderate changes in endpoint selection.
Improving endpoint reliability or incorporating additional geometric cues could
make the update range more robust.

\paragraph{Monocular ambiguity.}
The streaming mapper inherits uncertainty from the frame-level monocular
predictor, particularly for occluded regions and thin structures. Multiple
observations can reduce transient errors, but cannot guarantee recovery when the
same ambiguity persists across views.

\end{document}